%% file: words-to-hues.tex
\pdfoutput=1
\documentclass[11pt]{article}

\usepackage[final]{acl}

\usepackage{times}
\usepackage{latexsym}
\usepackage[T1]{fontenc}
\usepackage[utf8]{inputenc}
\usepackage{microtype}
\usepackage{inconsolata}
\usepackage{graphicx}
\usepackage{booktabs}
\usepackage{multirow}
\usepackage{subcaption}
\usepackage{amsmath}
\usepackage{xcolor}
\usepackage{amssymb}
\usepackage{longtable}
\usepackage{tabularx}
\usepackage{xfrac}
\usepackage{placeins}

\definecolor{myblue}{HTML}{1F77B4}
\definecolor{myred}{HTML}{D62728}
\definecolor{mygreen}{HTML}{2CA02C}
\definecolor{stablegreen}{HTML}{D4EDDA}
\definecolor{unstablered}{HTML}{F8D7DA}
\definecolor{lightgreen}{HTML}{C3E6CB}
\definecolor{lightyellow}{HTML}{FFEEBA}
\definecolor{lightred}{HTML}{F5C6CB}
\definecolor{lightblue}{RGB}{173, 216, 230}
\definecolor{lightyellow}{RGB}{255, 255, 204}
\definecolor{lightpink}{RGB}{255, 204, 204}
\definecolor{lightgray}{RGB}{240, 240, 240}
\definecolor{myRoyalBlue}{HTML}{4169E1}
\definecolor{myMagenta}{HTML}{FF00FF}
\definecolor{myAquaMarine}{HTML}{7FFFD4}
\definecolor{myPurple}{HTML}{A020F0}
\definecolor{myCoral}{HTML}{FF7F50}
\definecolor{SeaGreen}{HTML}{2E8B57}
\definecolor{lightgreenRGB}{RGB}{204, 255, 204}

\newcommand{\qwenicon}{%
  \raisebox{-0.15ex}{\includegraphics[height=1em]{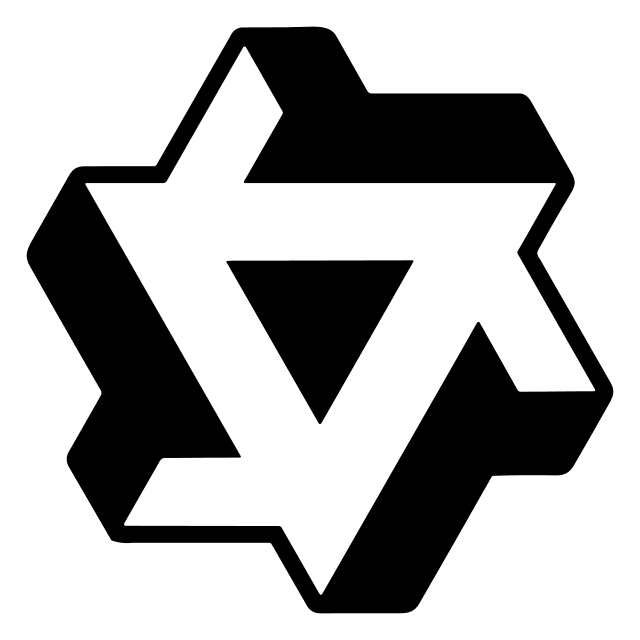}}%
}

\newcommand{\llamaicon}{%
  \raisebox{-0.15ex}{\includegraphics[height=1em]{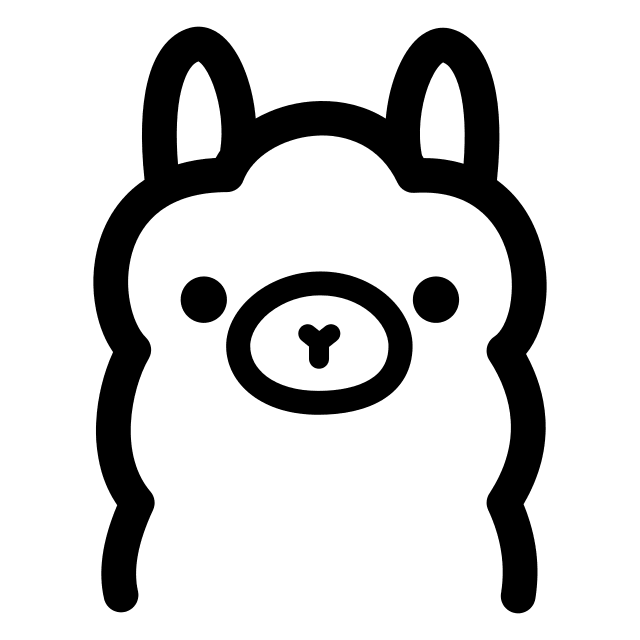}}%
}

\newcommand{\qwenSmall}{%
 \qwenicon\textsubscript{7}%
}

\newcommand{\qwenBig}{%
   \qwenicon\textsubscript{72}%
}

\newcommand{\llamaSmall}{%
  \llamaicon\textsubscript{8}%
}

\newcommand{\llamaBig}{%
  \llamaicon\textsubscript{70}%
}

\usepackage{xcolor}

\title{From Words to Hues: How LLM Representations Align\\
with Human Colour-Naming Geometry}

\author{
  \textbf{Rafique Ahmed\textsuperscript{1}},
  \textbf{Dimitris Mylonas\textsuperscript{1}},
  \textbf{Giovanni Luca Masala\textsuperscript{2}},
  \textbf{Alexandros Koliousis\textsuperscript{1}}
\\
  \textsuperscript{1}Northeastern University London, UK \quad
  \textsuperscript{2}University of Kent, UK
\\
  \small{
    \texttt{\{ahmed.rafi,dimitris.mylonas,alexandros.koliousis\}@nulondon.ac.uk},
    \texttt{g.masala@kent.ac.uk}
  }
}

\begin{document}

\maketitle

\begin{abstract}
Colour provides a controlled domain
for testing whether text-only language models
recover structure derived from human colour perception
without direct visual grounding.
Colour naming data mapped onto a
well-characterised perceptual space provide
empirical estimates of colour-category similarity.
We ask whether language models encode
not only direct colour-word associations but
also
human colour-naming geometry.
We study compact colour lexicons
for British English (32 terms),
Spanish (31), and French
(27), extracting layer-wise
hidden states from instruction-tuned
Llama-3.1 and Qwen-2.5 models
at 7--8B and 70--72B scales.
For each term, models
generate five related colour names
(lexical neighbours),
whose token-level hidden states
are averaged into a lexical-neighbourhood
centroid.
Representational Similarity Analysis against 
human-derived similarity
matrices shows consistent upper-layer alignment.
Label-permutation and cross-colour scrambling
controls show that this alignment depends
on the correct colour-term correspondence.
Multidimensional
scaling and Procrustes alignment 
show partial recovery
of hue-circle geometry.
Basic colour terms show stronger global
alignment and more stable circular ordering,
while non-basic terms retain weaker but
structured hue relations. 
Hue-sorting
probes provide complementary evidence that
the recovered structure is partly accessible in
model outputs. 
Overall, the hidden-state geometry of
model-generated lexical neighbourhoods
partially recovers human colour-naming geometry,
which is itself grounded in perceptual colour space.\footnote{\raggedright Project page: \url{https://rafiquea03.github.io/words-to-hues}}
\end{abstract}

\section{Introduction}
\label{sec:intro}

Can language models recover perceptual structure
from linguistic form alone, 
without direct sensory grounding
\citep{bender2020climbing,bisk2020experience}?
Large language models (LLMs) encode rich
relational and factual knowledge from text
\citep{petroni2019language}, but it remains
unclear whether their representations preserve
perceptually grounded structure.

Colour provides a strong test case:
its perceptual geometry is well characterised, 
and its relation to language
is empirically tractable.
Human colour
vision is grounded in LMS cone photoreceptor
fundamentals \citep{stockman2000spectral},
and modern colour appearance spaces, such
as CAM16-UCS \citep{li2017comprehensive},
provide perceptually uniform coordinates in
which distances between colours approximate
perceived differences.
On the linguistic side, 
speakers categorise continuous 
colour space into discrete names; their 
distributions
over colour space 
provide empirical estimates of 
lexical colour-category similarity \citep{heer2012color}.

Colour lexicons are rich and variable,
with a smaller set shared across speakers and
languages
\citep{gage1999color}.
\citet{berlin1991basic}
identified cross-cultural patterns in colour
naming and proposed a universal inventory
of 11 basic colour terms
(BCTs), such as \textit{red} and
\textit{yellow}. Yet BCTs alone provide
insufficient coverage of colour space
\citep{sturges1995locating}:
free-naming studies show that speakers
typically use around 30 colour names
\citep{derefeldt1995colour,griffin2019categorical}.
Indispensable lexicons offer a principled
compromise
\citep{mylonas2026colour},
identifying compact sets of terms sufficient
to cover the sampled colour space while
retaining finer-grained lexical distinctions.
These lexicons are suitable for testing whether
LLMs recover human colour-naming structure.

Prior work gives a mixed picture of
perceptual structure in language models.
Internal representations of English colour
terms align with perceptual structure in
encoder-based models
\citep{abdou2021can}, and GPT outputs
reflect colour structure in prompted tasks
\citep{kawakita2024gromov,marjieh2024large}.
However, smaller models' judgements about typical
object colours track
object--colour co-occurrence in text
\citep{paik2021world,liu2022ever}.
More broadly, language-only models can fail
on tasks requiring visual or auditory properties
of linguistic form \citep{lee2024language}. 
It remains open whether
the hidden states
of decoder-only LLMs recover the structure of
human colour naming.

We test whether decoder-only LLM hidden states preserve
human colour-term similarity and recover
the circular geometry of hue
across languages and lexical categories. 
Our analysis uses colour-naming data collected through
the shared experimental framework of
\citet{mylonas2010online}.
We use the indispensable lexicons of
\citet{mylonas2026colour} and derive a Spanish lexicon with the same procedure, giving
compact indispensable lexicons---32 terms
for British English, 31 for Spanish, and
27 for French---spanning 
both BCTs and
finer-grained non-basic colour terms
(non-BCTs).

We evaluate four instruction-tuned
open-weight models across two architectural
families and two parameter scales:
Llama-3.1 (8B, 70B) \citep{grattafiori2024llama} and Qwen-2.5
(7B, 72B) \citep{qwen2024qwen25}. 
Both families are evaluated in all three
languages, enabling comparisons across
architecture and scale under a shared
experimental design.

We generate related colour names to sample
each model's lexical neighbourhood for a
source term, then average their hidden states
into a lexical-neighbourhood centroid.
This aggregation reduces sensitivity to
idiosyncratic token-level variation.
The probe therefore measures the geometry of
model-generated lexical neighbourhoods around
colour terms, which may correlate with, but is
not equivalent to, the geometry of colour
concepts themselves.

In our design,
the perceptual grounding resides in the human
reference: naming distributions over stimuli
sampled across CAM16-UCS tie each term to a
region of perceptual colour space. The LLM
contributes only relational structure among
words. Alignment therefore shows that model
representations recover geometry correlated
with human colour-naming structure, not that
LLMs encode perceptual colour space as humans
do. A plausible account is that models recover
highly structured linguistic regularities
produced by communities of visually grounded
speakers.

We focus on hue because it is central
to colour naming and a dominant dimension
of colour perception
\citep{hedjar2024super}.
Hue is also the attribute whose standard
definition is framed in terms of colour names:
the attribute according to which an area appears
similar to red, yellow, green, or blue, or to a
combination of adjacent pairs of these
considered in a closed ring
\citep[term 17-22-067]{cie2020ilv}.
Its reference structure is thus both lexically
mediated and circular: hue is the
dimension where a lexical representation could
in principle recover the reference geometry, and
it provides a known global target for reconstruction
rather than only pairwise similarity.
 We evaluate
representations using four complementary
analyses. 
First, layer-wise Representational Similarity
Analysis (RSA) compares model-derived
representational similarity matrices with
human-derived colour-term similarity matrices. Second,
multidimensional scaling (MDS) and Procrustes alignment test whether
hidden-state geometry recovers hue-circle
structure. Third, an exploratory analysis examines
the relation between lexical frequency
and hue-reconstruction stability. Fourth,
hue-sorting probes test
whether this structure is accessible in
model outputs.

Across models and languages, upper-layer hidden-state
geometry aligns with human-derived colour
similarity.
BCTs show stronger global hue alignment
and more stable circular ordering, while
non-BCTs retain weaker but structured
hue relations. Higher lexical frequency tends to be 
associated, tentatively,
with more stable hue reconstruction.
Hue-sorting probes provide complementary evidence
that part of this structure is accessible
in model outputs.
Our main contributions are:
\begin{enumerate}
\item 
To our knowledge, we provide
the first test of whether layer-wise
hidden-state geometry in decoder-only LLMs
recovers the circular geometry of hue,
across three languages and for both
BCTs and non-BCTs.

\item We introduce lexical-neighbourhood aggregation
as a probe of the local colour-term geometry
of generative LLMs,
showing that the resulting hidden-state geometry
aligns consistently with human colour-naming similarity
across models and languages.
Permutation and scrambling controls support
the colour-term specificity of this alignment.

\item We show that hue recovery differs by
lexical category: BCTs generally yield stronger
global alignment and more stable circular
ordering, while non-BCTs retain structured
relative hue relations.
\end{enumerate}

\section{Related Work}

Colour research has long studied links
between language and perception.
\citet{berlin1991basic} proposed 
a universal
inventory of 11 basic colour terms,
but the criteria used to identify them have
been questioned on cross-linguistic grounds
\citep{biggam2012semantics}. Early work
was also limited: it sampled only
highly saturated surface colours
\citep{berlin1991basic,lindsey2014color},
restricted responses to monolexemic
terms, and used small participant samples
\citep{boynton1987locating,sturges1995locating}.
Later work linked colour categories to
perceptual structure and communicative efficiency
\citep{gibson2017color,zaslavsky2018efficient},
but largely retained these constraints.

Unconstrained online naming experiments
\citep{moroney2003unconstrained,munroe2010xkcd}
show that speakers
typically use around 30 terms to cover
colour space
\citep{derefeldt1995colour,griffin2019categorical}.
The colour-naming project introduced by
\citet{mylonas2010online} collected
unconstrained responses to an approximately
perceptually uniform sampling of colour space
from large participant samples across more
than 27 languages, including British English,
Spanish, and French.
Using data from this project,
\citet{mylonas2026colour} derived compact
indispensable lexicons for British English
and French.

Recent work has asked whether language
models capture perceptual colour structure
without direct visual input.
\citet{kawakita2024gromov} prompt GPT
models to rate colour-pair dissimilarities
and compare the resulting geometry with
human perceptual data, 
finding stronger alignment for GPT-4
than GPT-3.5.
\citet{marjieh2024large} show that GPT
similarity ratings for colour pairs specified
as HEX codes correlate with human judgements,
and that GPT-4 partly reproduces
cross-linguistic differences in colour naming.
Both studies probe colour structure
through prompted outputs rather than
hidden-state representations.
\citet{abdou2021can} use RSA to show
that hidden-state representations of
single-word English colour terms in
BERT, RoBERTa, and ELECTRA align
with human perceptual colour structure.
Their analysis is restricted to English
and encoder-only models.

A complementary line of work examines
grounded colour knowledge through
object-colour prediction, coordinate mapping,
and comparative-description tasks.
\citet{paik2021world} and
\citet{liu2022ever} ask models
to predict typical colours of common objects: smaller models track object--colour
co-occurrence in text, whereas larger ones track
human judgements more closely.
\citet{zhu2024recovering} infer
object-colour representations from
GPT-4's judgements of which HSL colours
best match named objects (e.g., lemon).
\citet{patel2022mapping} provide
GPT-3 with example mappings between
colour terms and RGB coordinates and test
whether it can name held-out colours from
their coordinates.
\citet{loyola2023perceptual} compare
embedding-to-colour-space alignment with
few-shot prediction of colour comparatives
between pairs of descriptions:
alignment declines for more subjective
and abstract descriptions, 
whereas
comparative prediction remains relatively
robust.

\citet{schiekiera2026associations} compare
the geometry of word associations in
model outputs and hidden states, while
\citet{suresh2023conceptual} show that
output structure can depend on the
probing task. We therefore treat hidden-state
geometry and hue-sorting performance
as complementary but distinct probes.

\citet{mylonas2026colour} show, using
prompted LLM outputs, that plausible
lexical translations need not preserve
perceptual category structure across languages,
highlighting a mismatch between word-level
and perceptual correspondence in colour
naming. We extend this line of inquiry
to internal representations by
comparing layer-wise model-derived similarity matrices 
with
human-derived ones for British
English, Spanish, and French.

In sum, colour structure in language models
has been studied through prompted judgements
and behavioural outputs of generative models
\citep{kawakita2024gromov,marjieh2024large},
and through hidden states of single English
colour terms in encoder-only models
\citep{abdou2021can}. Our contribution is
narrower: we test whether layer-wise hidden-state
geometry in decoder-only LLMs recovers the
circular geometry of hue, across multiple
languages and for both basic and non-basic
colour terms.

\section{Methodology}

Our experimental design combines a
controlled generation task with layer-wise
representational analysis. For each colour
term, we prompt an instruction-tuned LLM
to generate five related colour names in the
corresponding language. This samples a
lexical neighbourhood for the
source term while keeping the prompt
format fixed across colours and languages.
We extract token-level hidden states for the generated
names across transformer layers
and average them into lexical-neighbourhood
centroids. Layer-wise RSA identifies where
these centroids best align with
human-derived colour-term similarity matrices.
At the layer with the highest RSA alignment, 
we apply MDS
\citep{torgerson1952multidimensional}
and Procrustes alignment
\citep{gower1975generalized}
to examine whether the resulting geometry
recovers hue-circle structure.

\subsection{Datasets}
\label{datasets}
Our analysis requires 
colour naming
data that are comparable across languages
and broad enough to estimate colour-term
similarities over perceptual space.
Existing datasets are restricted to English \citep{munroe2010xkcd}, limited to highly saturated surface colours \citep{cook2005world,lindsey2014color,kim2019color}, or both.

We use three datasets collected through
the online colour-naming project introduced by
\citet{mylonas2010online}, following a shared
experimental procedure. 
In these unconstrained naming experiments,
participants view colour stimuli sampled to
approximately cover perceptual colour space and
freely type a name for each stimulus, rather than
selecting from a predefined list. Aggregating the
responses yields, for each colour name $w$, a
distribution $P(c\mid w)$ over the stimuli
associated with that name \citep{heer2012color},
from which we derive human similarity
(\S\ref{sec:rsa_method}).
The British English and French datasets
were previously published by
\citet{mylonas2026colour}. The Spanish data
were collected through the ColorNaming project
using the same protocol; we use the responses
available at the time of our analysis. The full
Spanish dataset will be released with a separate
publication. We derived the Spanish indispensable
lexicon ourselves
(\S\ref{indispensable_colour_names}).
The British English
({\small \textsf{BrEn}}), Spanish
({\small \textsf{Es}}), and French
({\small \textsf{Fr}}) datasets contain
responses from 
600, 250, and 153
participants, respectively.
The shared stimulus set comprises
600 colour samples. After preprocessing,
the datasets contain 510, 995, and 276
unique colour terms, respectively.

\begin{figure*}[t]
    \centering
    \begin{minipage}[t]{0.32\textwidth}
        \centering
        \includegraphics[width=0.7\textwidth]{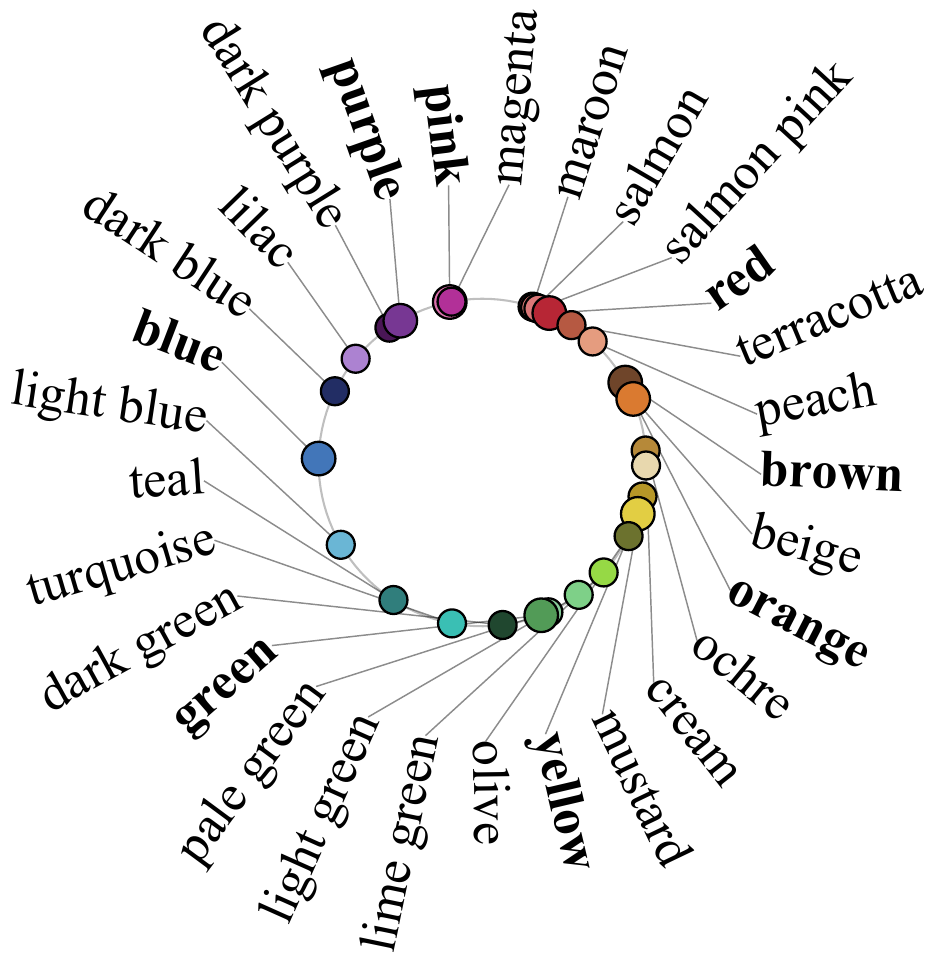}
        \subcaption{\textsf{BrEn}}
        \label{fig:wheel_be}
    \end{minipage}
    \hfill
    \begin{minipage}[t]{0.32\textwidth}
        \centering
        \includegraphics[width=0.7\textwidth]{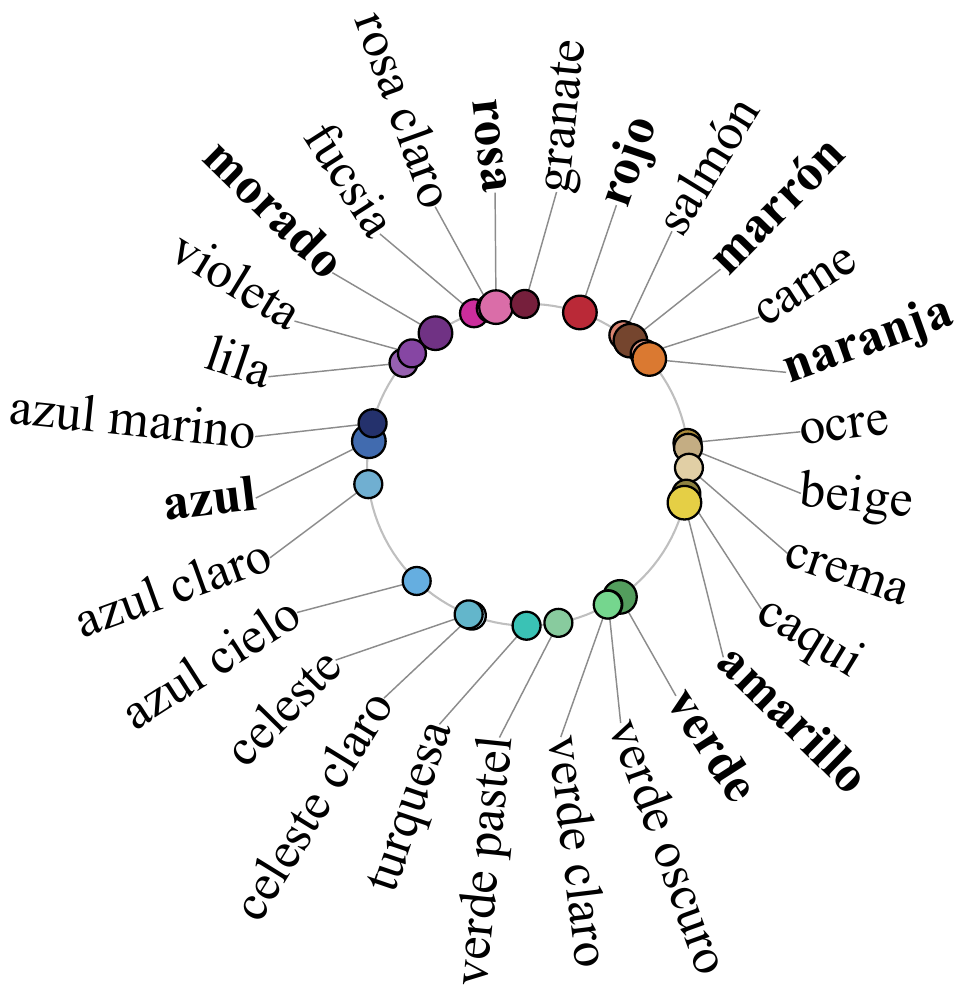}
        \subcaption{\textsf{Es}}
        \label{fig:wheel_es}
    \end{minipage}
    \hfill
    \begin{minipage}[t]{0.32\textwidth}
        \centering
        \includegraphics[width=0.7\textwidth]{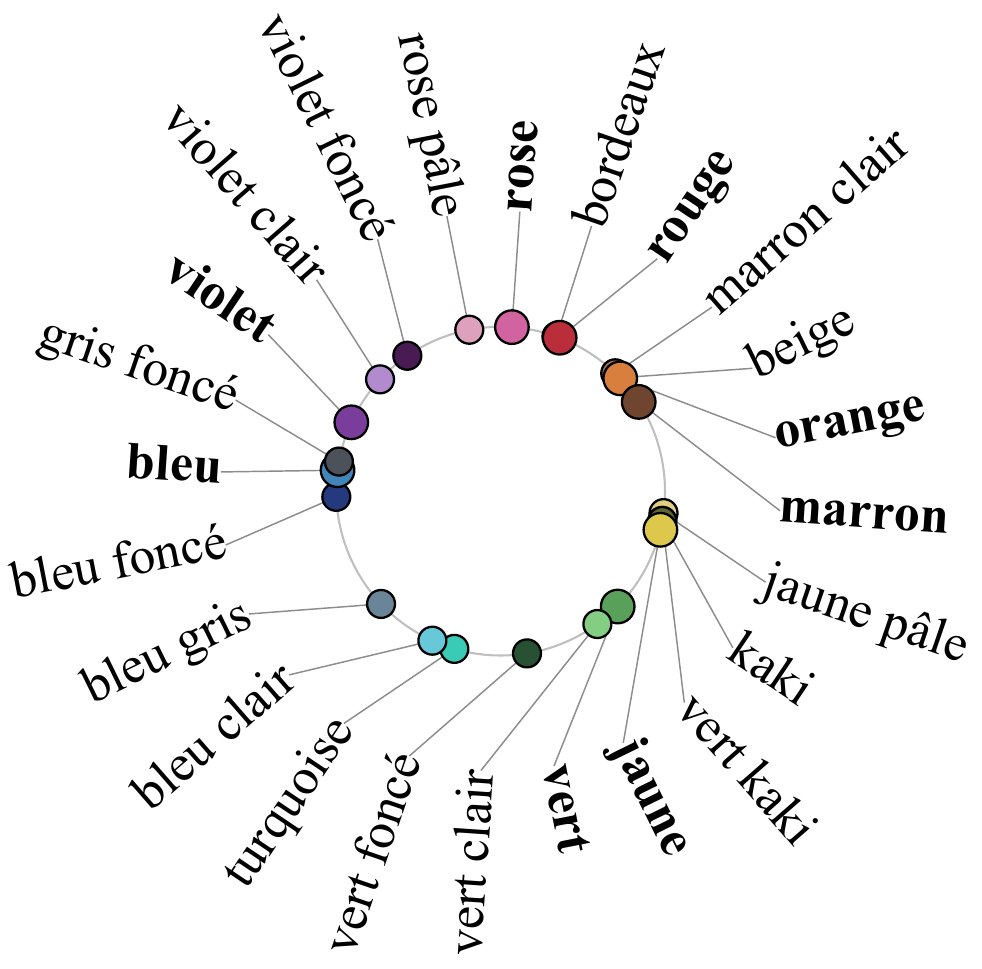}
        \subcaption{\textsf{Fr}}
        \label{fig:wheel_fr}
    \end{minipage}
    \caption{Hue wheels for the indispensable
colour lexicons. Each dot's angle is the
CAM16-UCS hue angle of the term's focal colour
(\S\ref{sec:hue_method}); all dots lie at a fixed
radius, which carries no information. Labels are
evenly spaced for legibility and linked to their
dots, without altering dot positions. Bold labels
indicate basic colour terms.}
    \label{fig:indispensable_wheels}
\end{figure*}

\subsection{Indispensable Colour Terms}
\label{indispensable_colour_names}

Unconstrained colour naming produces many distinct expressions, including rare terms, near-synonyms, and multiword descriptions. This diversity reflects natural language use but creates sparse naming distributions and complicates cross-linguistic comparison. Identifying the minimal set of terms needed to name all colours across languages is a long-standing question in colour science \citep{berlin1991basic,derefeldt1995colour,griffin2019categorical}.

Following \citet{mylonas2026colour}, we
define indispensable colour terms as
compact sets sufficient to cover the
sampled colour space, identified by fitting a colour-naming model to predict the optimal name for every point on a systematic CAM16-UCS grid. We use the
published {\small \textsf{BrEn}} (32 terms)
and {\small \textsf{Fr}} (27 terms)
lexicons. For {\small \textsf{Es}},
we derive a 31-term lexicon from the 
naming data (\S\ref{datasets})
using the same procedure.

These lexicons include basic and
non-basic terms, as well as
monolexemic and multiword expressions.
This preserves naturally occurring lexical
variation while reducing sparsity.
We focus on these compact lexicons because
they provide a reproducible vocabulary
with human-derived naming distributions
for every included term.
Figure~\ref{fig:indispensable_wheels}
shows hue wheels for all three lexicons.

\subsection{Colour-term Representations}

We extract hidden states from four
instruction-tuned models:
Llama-3.1-8B
($L\!=\!32$, $d\!=\!4096$),
Llama-3.1-70B
($L\!=\!80$, $d\!=\!8192$),
Qwen-2.5-7B
($L\!=\!28$, $d\!=\!3584$), and
Qwen-2.5-72B
($L\!=\!80$, $d\!=\!8192$),
where $L$ is the number of
layers (transformer blocks, numbered from 1) and $d$ is the hidden-state
dimension. All four models are evaluated
in all three languages.

For each colour term and language,
we prompt each model to generate five
closely related colour names; the prompt
requests ``synonyms'', and the exact prompts
are given in \S\ref{apx:prompts}.
Because the outputs are often related colour
names rather than strict synonyms, we refer to
them as lexical neighbours.
We use five names because
RSA alignment plateaus after three
names and remains stable through five
(\S\ref{app:synonym_count}).
We repeat
each experiment five times using different
random seeds.
We generate with temperature
$0.6$ and top-$p$ sampling with
$p=0.9$.

For each run, we record hidden states
at every generated token using
NDIF~\citep{fiotto2024nnsight}, producing
$\mathbf{H}\in\mathbb{R}^{T\times L\times d}$,
where $T$ is the number of generated tokens
and $\mathbf{h}_{t,\ell}\in\mathbb{R}^d$
is the hidden state for token $t$ at
layer $\ell$. Let $\mathcal{T}_i$
denote the token indices of the
$i$-th generated name, where
$i\in\{1,\dots,5\}$. For clarity, we
omit the run index. We
first average within each generated name, then
average over the five vectors:
\[
\mathbf{v}_{i,\ell}
=
\frac{1}{|\mathcal{T}_i|}
\sum_{t\in\mathcal{T}_i}
\mathbf{h}_{t,\ell},
\quad
\mathbf{z}_{w,\ell}
=
\frac{1}{5}
\sum_{i=1}^{5}
\mathbf{v}_{i,\ell}.
\]

For multi-token names, we first average token states within each name and then average the five name vectors to obtain the centroid. This gives the per-run centroid; \S\ref{sec:rsa_method} describes how runs are pooled. The centroid is therefore not the hidden state of the target term itself, but a representation of the model-generated lexical neighbourhood around it. 
Generated names need not match the human
lexicon exactly: the probe tests whether
local colour-name neighbourhoods align with
human colour-naming geometry, rather than
whether models reproduce particular lexicon items.
Generation is autoregressive, so later names are conditioned on the prompt and earlier generated names. We compare these representations with direct-term baselines in \S\ref{app:direct_term_baseline}.

\subsection{Representational Similarity Analysis}
\label{sec:rsa_method}

RSA compares the relational structure
of model representations with a
human-derived colour-naming reference. For
each language, we construct two matrices
over the same colour lexicon: a
human colour-term similarity matrix derived
from naming data, and a model representational similarity matrix (RSM)
derived from pairwise correlations between
hidden-state centroids. %

The human-derived matrices are computed
over the indispensable lexicons described
in \S\ref{indispensable_colour_names}, yielding
$32\!\times\!32$, $31\!\times\!31$,
and $27\!\times\!27$ matrices for
{\small \textsf{BrEn}}, {\small \textsf{Es}},
and {\small \textsf{Fr}}, respectively.
Each colour term $w$ is represented
by the conditional probability $P(c \mid w)$
over colour stimuli $c$, normalised
such that $\sum_c P(c \mid w)=1$ \citep{heer2012color}.
For two terms with distributions $P$
and $Q$, we compute Jensen--Shannon
divergence (JSD)
\citep{lin1991divergence}:
\[
\mathrm{JSD}(P\|Q)
=
\frac{1}{2}D_{\mathrm{KL}}(P\|M)
+
\frac{1}{2}D_{\mathrm{KL}}(Q\|M),
\]
where $M={(P+Q)}/{2}$. 
We define human
colour-term similarity as
$1-\sqrt{\mathrm{JSD}(P\|Q)}$, which equals
1 for identical naming distributions and
decreases as they diverge.

For model-derived matrices, we average each lexical
neighbour's representation across the runs in which
it was generated, then average across neighbours,
for each model, language, and layer. At each layer,
we mean-centre the centroids across terms
to reduce hidden-state anisotropy
\citep{schiekiera2026associations}, then
compute pairwise Pearson correlations between
centroids, yielding one model RSM
per model, language, and layer. 
RSA is Kendall's $\tau$
between the upper triangles of the model
RSM and the human-derived similarity matrix,
yielding a layer-wise RSA profile for
each model and language.
The human and model measures differ in form
because they compare different data types:
probability distributions and continuous
vectors. We test alternative similarity
definitions on both sides and an alternative
RSA statistic in \S\ref{app:robustness}.
Main and hue analyses (\S\ref{sec:hue_method}) use
these run-pooled centroids; error bars show the
SD of RSA $\tau$ computed separately from each
run's centroids.

\subsection{Hue Structure Analysis}
\label{sec:hue_method}

RSA tests whether colour-term
centroids 
preserve
human-derived colour-name similarity.
We next ask whether they
also recover the circular geometry
of hue. For each model and
language, we select $\ell^*$, the
layer with the highest mean-centred
RSA $\tau$.

We analyse basic and non-basic colour
terms separately. The BCT set contains
eight chromatic and three achromatic
terms per language, following
\citet{berlin1991basic} for
{\small \textsf{BrEn}},
\citet{lillo2018basic} for
{\small \textsf{Es}},
and \citet{morgan1993basic} for
{\small \textsf{Fr}}. 
For the BCT analysis, hue reconstruction
uses only the eight chromatic terms.
The non-BCT sets contain 21 terms
for {\small \textsf{BrEn}}, 20 for
{\small \textsf{Es}}, and 16 for
{\small \textsf{Fr}}.\footnote{Non-BCT sets include some low-chroma terms (e.g., \textit{beige}, \textit{cream}, \textit{gris fonc\'{e}}, \textit{bleu gris}), whose hue angles are less stable.}

For each colour set, we construct
a model RSM at layer $\ell^*$
from Pearson correlations $r_{ij}$
between mean-centred colour-term centroids.
We convert
$r_{ij}$ to normalised angular
dissimilarities,
$d_{ij} = {\arccos(r_{ij})}/{\pi}$,
and apply classical MDS \citep{torgerson1952multidimensional} to
obtain a three-dimensional embedding \citep{bonnardel2016perceptual}.
For hue reconstruction, we use the
first two MDS dimensions, denoted
$\mathrm{MDS}_1$ and $\mathrm{MDS}_2$,
because they capture 
the dominant variation
in the MDS embedding and match the
chromatic CAM16-UCS $(a,b)$ plane,
where hue is defined as an angle.

Reference coordinates are obtained by assigning
each colour term a focal colour: the colour
sample with the highest within-category agreement,
i.e., the highest $P(c\! \mid\! w)$ for term
$w$ \citep{heer2012color}. Ties are
resolved by taking the mean coordinates. The
resulting focal RGB values are converted to
CAM16-UCS coordinates.

Achromatic terms---black, white, and
grey in {\small \textsf{BrEn}} and
their equivalents in {\small \textsf{Es}}
and {\small \textsf{Fr}}---do not define
hue, so they are excluded from hue
reconstruction. For residual visualisation,
they are projected into the learned space
using the Nystr\"om extension
\citep{bengio2003out}.

We align $\mathrm{MDS}_1$ and $\mathrm{MDS}_2$ to
the reference
CAM16-UCS $(a,b)$ coordinates using
Procrustes analysis
\citep{gower1975generalized}.
Both configurations are centred and scaled to unit norm, and the fit allows rotation or
reflection, so alignment is evaluated
on relative geometry rather than
position, scale, or orientation.
We report Procrustes disparity as
the alignment error. To assess
significance, we compare the observed
disparity against a null distribution
from 10{,}000 
random permutations of
the colour-term labels.

We extract hue angles from the
aligned coordinates as
$\theta_{\mathrm{LLM}}
=
\operatorname{atan2}(\mathrm{MDS}_2,\mathrm{MDS}_1)$
and
$\theta_{\mathrm{ref}}
=
\operatorname{atan2}(b,a)$,
mapping both to $[0^\circ,360^\circ)$.
We compare recovered and
reference hue structure with two
metrics:
(\emph{i})
Kendall's $\tau$ over pairwise
circular hue distances measures whether
relative hue geometry is preserved,
while remaining invariant to rotation
and reflection.
(\emph{ii})
Circular
displacement measures the minimum circular
rank distance between each colour term's
reference hue rank and its LLM-induced
hue rank. 
Before computing displacement, we choose
the circular shift that minimises
mean displacement across terms, since
hue rank has an arbitrary starting
point on the circle.

\section{Results}
\label{sec:results}

We evaluate whether LLM colour-term
representations align with human-derived colour-naming 
structure through layer-wise RSA
(\S\ref{sec:rsa_results}), 
hue reconstruction
(\S\ref{sec:mds_results}), 
lexical-frequency
analysis (\S\ref{sec:frequency_results}),
and output-level hue sorting
(\S\ref{sec:sorting_results}). 

When prompted for lexical neighbours
of each indispensable colour term
(\S\ref{indispensable_colour_names}),
models produced 109--140 unique colour
names for {\small \textsf{BrEn}},
148--284 for {\small \textsf{Es}},
and 140--247 for {\small \textsf{Fr}}.
The proportion of generated names attested
in the human naming data was highest for
{\small \textsf{BrEn}} (69--84\%),
lower for {\small \textsf{Es}} (29--58\%),
and lowest for {\small \textsf{Fr}}
(27--47\%), indicating uneven multilingual
lexical coverage. Coverage of the 11 basic colour terms
varied widely and was often low: 18--36\%
for {\small \textsf{BrEn}}, 9--82\%
for {\small \textsf{Es}}, and 0--45\%
for {\small \textsf{Fr}}. Thus, 
generated neighbours often omit
the basic terms themselves.
Full generated lexicons 
are provided 
for quality inspection 
in \S\ref{overlap}.

\subsection{RSA Alignment}
\label{sec:rsa_results}

\begin{figure}[t]
\centering

\begin{subfigure}{0.48\linewidth}
\centering
\includegraphics[
  width=0.90\linewidth,
  trim=0 235 200 20,
  clip
]{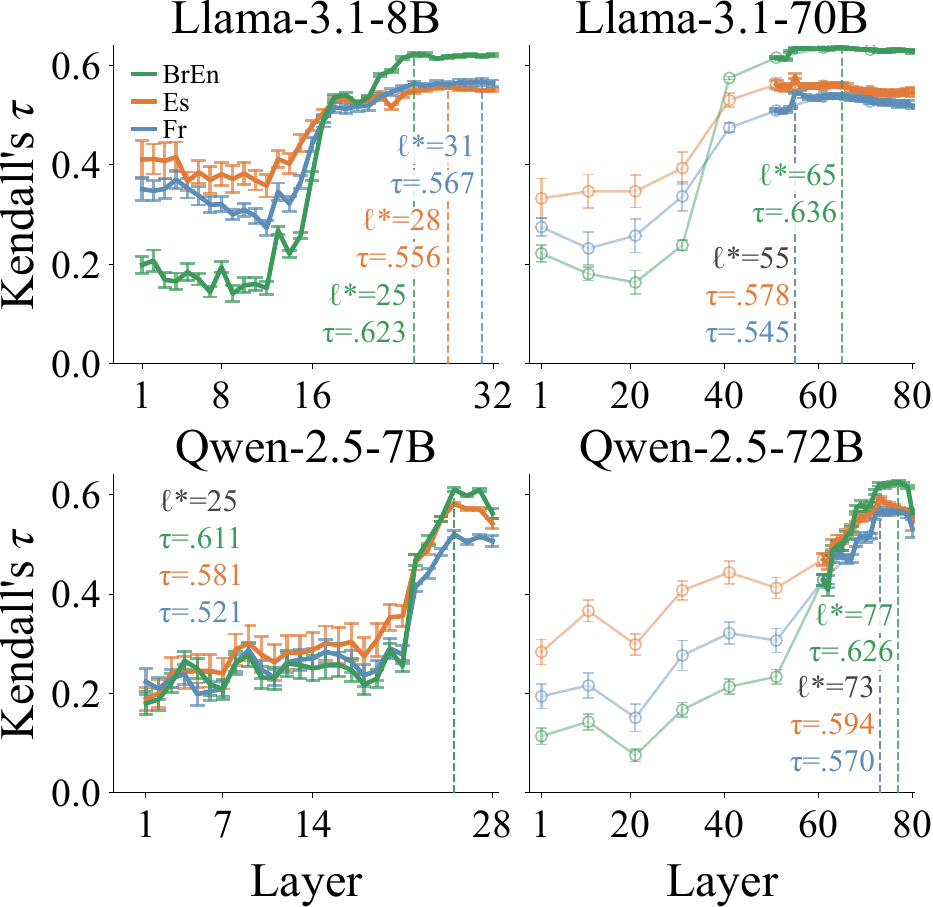}
\caption{Llama-3.1-8B}
\end{subfigure}
\begin{subfigure}{0.4\linewidth}
\centering
\includegraphics[
  width=0.90\linewidth,
  trim=249 235 0 20,
  clip
]{figs/rsa_all.pdf}
\caption{Llama-3.1-70B}
\end{subfigure}

\vspace{4pt}

\begin{subfigure}{0.48\linewidth}
\centering
\includegraphics[
  width=0.90\linewidth,
  trim=0 0 200 230,
  clip
]{figs/rsa_all.pdf}
\caption{Qwen-2.5-7B}
\end{subfigure}
\begin{subfigure}{0.4\linewidth}
\centering
\includegraphics[
  width=0.90\linewidth,
  trim=249 0 0 230,
  clip
]{figs/rsa_all.pdf}
\caption{Qwen-2.5-72B}
\end{subfigure}

\caption{Layer-wise RSA. Dashed lines mark
the best layer $\ell^{*}$; error bars
show $\pm 1$ SD across runs. 
Open circles mark layers evaluated in the initial coarse sweep; additional layers near the peak were evaluated during refinement for the two larger models.}
\label{fig:rsa_all}
\end{figure}

Lexical-neighbourhood centroids align 
with human colour-naming 
structure.
Figure~\ref{fig:rsa_all} shows layer-wise
RSA trajectories. Peak alignment occurs
in the upper transformer layers,
with
Kendall's $\tau$ 
ranging from $.521$
to $.636$ across conditions.

For {\small \textsf{BrEn}},
Llama-3.1-8B
reaches $\tau\!=\!.623$ at
$\ell^*\!=\!25$, Llama-3.1-70B reaches
$\tau\!=\!.636$ at $\ell^*\!=\!65$,
Qwen-2.5-7B reaches $\tau\!=\!.611$ at
$\ell^*\!=\!25$, and Qwen-2.5-72B reaches
$\tau\!=\!.626$ at $\ell^*\!=\!77$.
For {\small \textsf{Es}}, the corresponding
values are $\tau\!=\!.556$ at
$\ell^*\!=\!28$, $\tau\!=\!.578$ at
$\ell^*\!=\!55$, $\tau\!=\!.581$ at
$\ell^*\!=\!25$, and $\tau\!=\!.594$ at
$\ell^*\!=\!73$.
For {\small \textsf{Fr}}, they are
$\tau\!=\!.567$ at $\ell^*\!=\!31$,
$\tau\!=\!.545$ at $\ell^*\!=\!55$,
$\tau\!=\!.521$ at $\ell^*\!=\!25$,
and $\tau\!=\!.570$ at $\ell^*\!=\!73$.

Peak RSA does not
increase monotonically with model size:
both scales within each model family reach
comparable values. Cross-lingual variation
is also modest. {\small \textsf{BrEn}}
gives the strongest alignment, but
{\small \textsf{Es}} and {\small
\textsf{Fr}} reach similar upper-layer
values, indicating that the effect is
not restricted to English.
These results are robust to the choice of
similarity measure and RSA statistic: replacing
Pearson with cosine similarity changes peak
$\tau$ by less than $.0002$, and the peak layer
is unchanged across alternative human-similarity
definitions and Spearman's $\rho$ for Llama-3.1-8B
(\S\ref{app:robustness}).

We test whether lexical-neighbourhood aggregation adds information beyond the target colour term. For Llama-3.1-8B, centroids yield stronger upper-layer RSA than representations of the target term in either the prompt or generated output (\S\ref{app:direct_term_baseline}). For Llama-3.1-8B on {\small \textsf{BrEn}}, median aggregation yields nearly identical RSA to mean aggregation (\S\ref{app:median_aggregation}), and no individual generation position yields disproportionately strong alignment (\S\ref{app:synonym_position}).

We next test whether RSA depends on correctly matching colour terms across the human and model similarity matrices. Permuting colour labels in the human similarity matrix reduces RSA to chance (\S\ref{app:label permutation}). Similarly, rebuilding each centroid from names generated for other colours reduces RSA to chance (\S\ref{app:rand syn}). As correctly matched colour names progressively replace scrambled ones, alignment rises monotonically (\S\ref{app:real content}).

We also compare lexical-neighbourhood centroids with fastText embeddings of the source colour terms \citep{bojanowski2017enriching}, providing a static, non-contextual distributional baseline. Across all three languages, fastText embeddings yield substantially lower RSA than the centroid representations (\S\ref{app:static_baseline}).

Finally, we test whether instruction tuning drives RSA alignment by comparing Llama-3.1-8B-Instruct with its corresponding base model on {\small \textsf{BrEn}}. Despite differences in prompt format, the models reach comparable peak RSA, suggesting that instruction tuning is not the primary source of alignment (\S\ref{app:base_model_comparison}).

\subsection{Hue Reconstruction}
\label{sec:mds_results}

Recovered hidden-state geometries partially
preserve hue structure
across languages
and models.
Table~\ref{tab:mds_all} reports
Procrustes disparity, hue Kendall's
$\tau$, and mean circular displacement
(CD) for colour-term centroids at
the best RSA layer $\ell^*$.
Lower disparity indicates stronger global
geometric alignment, lower CD indicates
more stable circular hue ordering, and
higher hue $\tau$ indicates better
preservation of relative hue distances.
Tests on synthetic geometries confirm that
the pipeline identifies noisy circular
structure but not square or linear
structure (\S\ref{app:synthetic circle}).
Permutation tests found significant
Procrustes alignment in every condition.
All permutation tests yielded $p\!\leq\!.001$ except
non-BCTs in {\small \textsf{Fr}} with
Llama-3.1-70B ($p\!=\!.033$).

Hue Kendall's $\tau$ ranges from
$.226$ to $.705$. BCT sets generally show 
lower Procrustes disparity than non-BCT
sets ($.105$--$.282$ vs.\ $.197$--$.974$),
indicating stronger global alignment
for basic colour terms. Non-BCTs can 
nevertheless preserve
relative hue distances despite weaker
global fit. In
{\small \textsf{BrEn}} and {\small \textsf{Es}}, non-BCT hue
$\tau$ exceeds BCT hue $\tau$ for
all four models (e.g., BCT $\tau\!=\!.397$
vs.\ non-BCT $\tau\!=\!.619$ with
Qwen-2.5-7B),
suggesting that upper-layer geometry also
captures finer hue relations.

\begin{table}[t]
\centering
\resizebox{\columnwidth}{!}{%
\begin{tabular}{lrrrrrr}
\toprule
& \multicolumn{3}{c}{BCT} & \multicolumn{3}{c}{non-BCT} \\
\cmidrule(lr){2-4} \cmidrule(lr){5-7}
Model & Disp.~$\downarrow$ & $\tau~\uparrow$ & CD~$\downarrow$ 
& Disp.~$\downarrow$ & $\tau~\uparrow$ & CD~$\downarrow$ \\
\midrule
\multicolumn{7}{l}{\textit{{\small \textsf{BrEn}}}} \\[-2pt]
Llama-3.1-8B  & 0.105 & 0.534 & 0.25 & 0.281 & 0.569 & 0.95 \\
Llama-3.1-70B & 0.152 & 0.497 & 0.25 & 0.285 & 0.593 & 0.86 \\
Qwen-2.5-7B   & 0.153 & 0.397 & 0.25 & 0.252 & 0.619 & 0.57 \\
Qwen-2.5-72B  & 0.164 & 0.471 & 0.50 & 0.325 & 0.574 & 0.95 \\
\midrule
\multicolumn{7}{l}{\textit{{\small \textsf{Es}}}} \\[-2pt]
Llama-3.1-8B  & 0.196 & 0.381 & 0.25 & 0.250 & 0.606 & 0.80 \\
Llama-3.1-70B & 0.227 & 0.312 & 0.25 & 0.359 & 0.474 & 1.80 \\
Qwen-2.5-7B   & 0.252 & 0.328 & 0.25 & 0.272 & 0.584 & 1.30 \\
Qwen-2.5-72B  & 0.234 & 0.333 & 0.25 & 0.197 & 0.705 & 0.50 \\
\midrule
\multicolumn{7}{l}{\textit{{\small \textsf{Fr}}}} \\[-2pt]
Llama-3.1-8B  & 0.282 & 0.413 & 0.00 & 0.652 & 0.337 & 1.50 \\
Llama-3.1-70B & 0.231 & 0.508 & 0.00 & 0.974 & 0.226 & 2.38 \\
Qwen-2.5-7B   & 0.274 & 0.476 & 0.00 & 0.389 & 0.410 & 1.13 \\
Qwen-2.5-72B  & 0.276 & 0.333 & 0.50 & 0.371 & 0.483 & 0.88 \\
\bottomrule
\end{tabular}}
\caption{Hue reconstruction results at
$\ell^*$: Procrustes disparity (Disp.),
hue Kendall's $\tau$, and mean circular
displacement in rank positions (CD).}
\label{tab:mds_all}
\end{table}

\begin{figure*}[t]
\centering

\includegraphics[width=0.65\linewidth]
{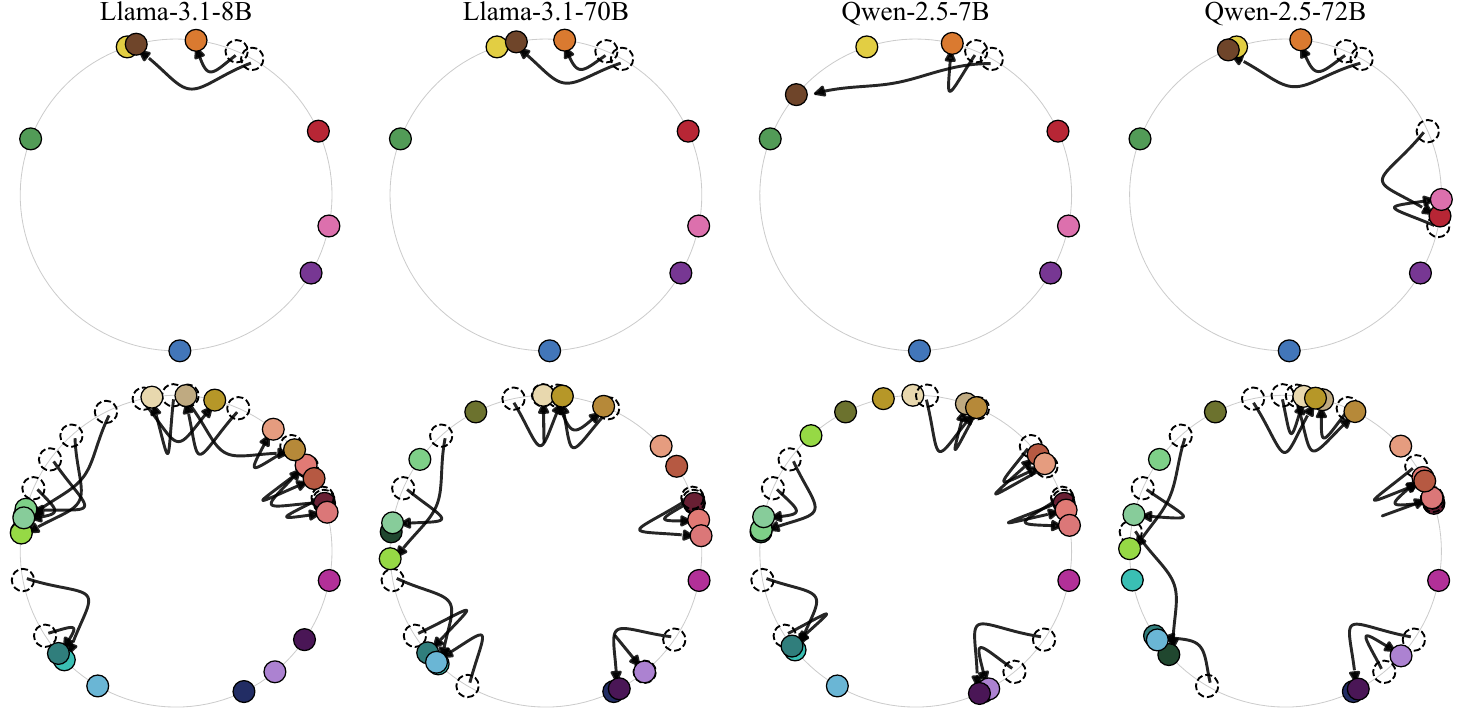}

\caption{Circular hue displacement
for {\small \textsf{BrEn}}, with BCTs (\emph{top})
and non-BCTs (\emph{bottom}).
Arrows show displacement from
reference to model-recovered hue positions
(Figure~\ref{fig:indispensable_wheels}).
Corresponding results for {\small \textsf{Es}}
and {\small \textsf{Fr}} appear in
\S\ref{app:circular_drift_extension}.}
\label{fig:circular_drift_bren}
\end{figure*}

Circular displacement sharpens this
BCT--non-BCT contrast. BCT sets show
stable circular ordering across all
languages and models, with CD ranging
from $.00$ to $.50$ rank positions.
Non-BCT sets show larger displacement
($.50$--$2.38$), indicating less stable
ordering among finer-grained colour terms.
The largest deviation occurs for
{\small \textsf{Fr}} with Llama-3.1-70B:
non-BCT $\mathrm{CD}\!=\!2.38$
and $\mathrm{Disp.}\!=\!.974$ ($p\!=\!.033$),
whereas BCT $\mathrm{CD}\!=\!0.00$,
indicating perfect circular ordering after
alignment.

Figure~\ref{fig:circular_drift_bren} visualises
circular hue-rank drift for
{\small \textsf{BrEn}} (see
\S\ref{app:circular_drift_extension}
for {\small \textsf{Es}} and
{\small \textsf{Fr}}), showing how
models shift colour terms relative to
reference hue positions. In {\small \textsf{BrEn}}, the largest positional
residuals fall on red, pink, green, and blue,
but BCT ordering errors are confined to the
boundary-sensitive pairs brown--orange (all
four models) and red--pink (Qwen-2.5-72B)
(see \S\ref{app:procrustes_residuals}
for per-colour residuals). Thus, even
when BCT sets have low CD,
local instability remains near category
boundaries. This
pattern is consistent with prior
findings of weaker naming consensus and
greater confusion in red--pink and
orange--brown regions
\citep{sturges1995locating,boynton1987locating}.

Because hue reconstruction uses only the
chromatic plane, lightness and saturation
modifiers in generated neighbours could inject
non-hue variance. Such modifiers occur in
$7.6\%$ of generated neighbours for
{\small \textsf{BrEn}}, $15.4\%$ for
{\small \textsf{Es}}, and $15.2\%$ for
{\small \textsf{Fr}} (\S\ref{overlap}). These
modifiers are compatible with stable global hue
ordering: {\small \textsf{Fr}} BCT displacement
is $0.00$ for three of four models
(Table~\ref{tab:mds_all}) despite one of the
highest modifier rates. Ordering errors
concentrate in boundary terms where lightness
contributes to the category distinction, although
we do not isolate the modifiers' contribution.

Against CAM16-UCS centroids from an independently collected German BCT dataset \citep{saji2025cross}, the same BCT representations give hue $\tau$ comparable to, and circular displacement identical to, the {\small \textsf{BrEn}} reference for all four models
(\S\ref{app:german_validation}).

In sum, BCTs generally show stronger
global alignment and more stable circular
ordering, while non-BCTs often preserve
relative hue distances despite weaker
global fit.

\subsection{Lexical Frequency and Hue Stability}
\label{sec:frequency_results}

\begin{figure}[t]
\centering
\includegraphics[width=1.0\linewidth]
{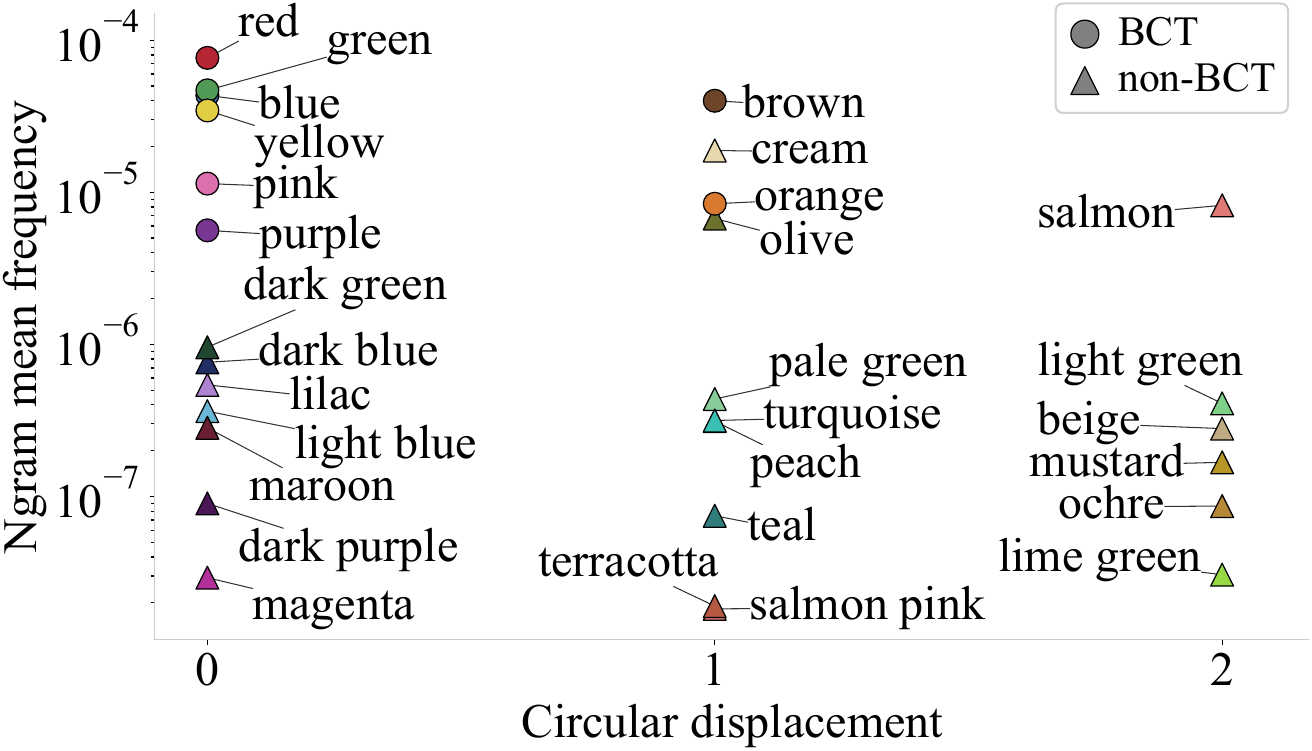}
\caption{Mean Google Books Ngram frequency
(1900--2020) versus circular displacement
(Llama-3.1-8B) for {\small \textsf{BrEn}}.}
\label{fig:ngram_displacement_en}
\end{figure}

We explore whether lexical frequency is
associated with hue-reconstruction error.
Mean Google Books Ngram
frequency (1900--2020) serves as
a proxy for model exposure to colour terms,
not a causal measure.\footnote{Colour-term frequency
does not capture model-specific token
frequencies or colour-sense disambiguation.}
We compare it with CD, the
rank-based hue-ordering error, for Llama-3.1-8B.

Figure~\ref{fig:ngram_displacement_en}
shows this relationship for
{\small \textsf{BrEn}}
(see \S\ref{app:ngram_frequency} for
{\small \textsf{Fr}} and
{\small \textsf{Es}}): higher-frequency
colour names tend to have lower
displacement. Spearman correlations show
a consistent negative trend across languages:
{\small \textsf{BrEn}} ($\rho\!=\!-0.36$,
$p\!=\!.053$, $n\!=\!29$),
{\small \textsf{Fr}} ($\rho\!=\!-0.60$,
$p\!=\!.002$, $n\!=\!24$), and
{\small \textsf{Es}} ($\rho\!=\!-0.32$,
$p\!=\!.099$, $n\!=\!28$). The
strongest frequency--displacement relationship
appears in {\small \textsf{Fr}}, the
language with the weakest non-BCT geometric
alignment. BCTs are generally higher-frequency
and have low displacement; many non-BCTs
are lower-frequency and have larger
displacement. 
Correlations are modest,
however, and significant only for
{\small \textsf{Fr}}. One tentative interpretation
is that where non-BCT geometry is weakest, the
remaining structure is more strongly associated
with term frequency; we do not claim that
frequency causally explains the cross-linguistic
differences.

Brown and orange are the exceptions: despite high
frequency, both are displaced
(Figure~\ref{fig:ngram_displacement_en}),
likely because hue-only analysis conflates
them; their main difference is
lightness, consistent with weaker
orange--brown naming consensus
\citep{sturges1995locating,boynton1987locating}.

\subsection{Hue Sorting Probe}
\label{sec:sorting_results}

We next test whether the recovered
hidden-state hue structure is accessible
in model outputs. We evaluate
{\small \textsf{BrEn}} hue sorting across
all four models, using the same
chromatic BCT (8 terms) and non-BCT
(21 terms) sets as in the reconstruction
analysis. Reference hue order is derived
from CAM16-UCS focal-colour hue angles.

In each run, the model receives a
randomised colour list and
sorts the terms in circular hue
order, starting and ending at a fixed
anchor colour (\S\ref{apx:prompts}).
We repeat the task using five seeds 
and compute Spearman's $\rho$
between model-generated hue ranks and
two references: the CAM16-UCS hue order
and the model's Procrustes-aligned
MDS hue order.

\begin{figure}[t]
\centering
\includegraphics[width=1.0\linewidth]{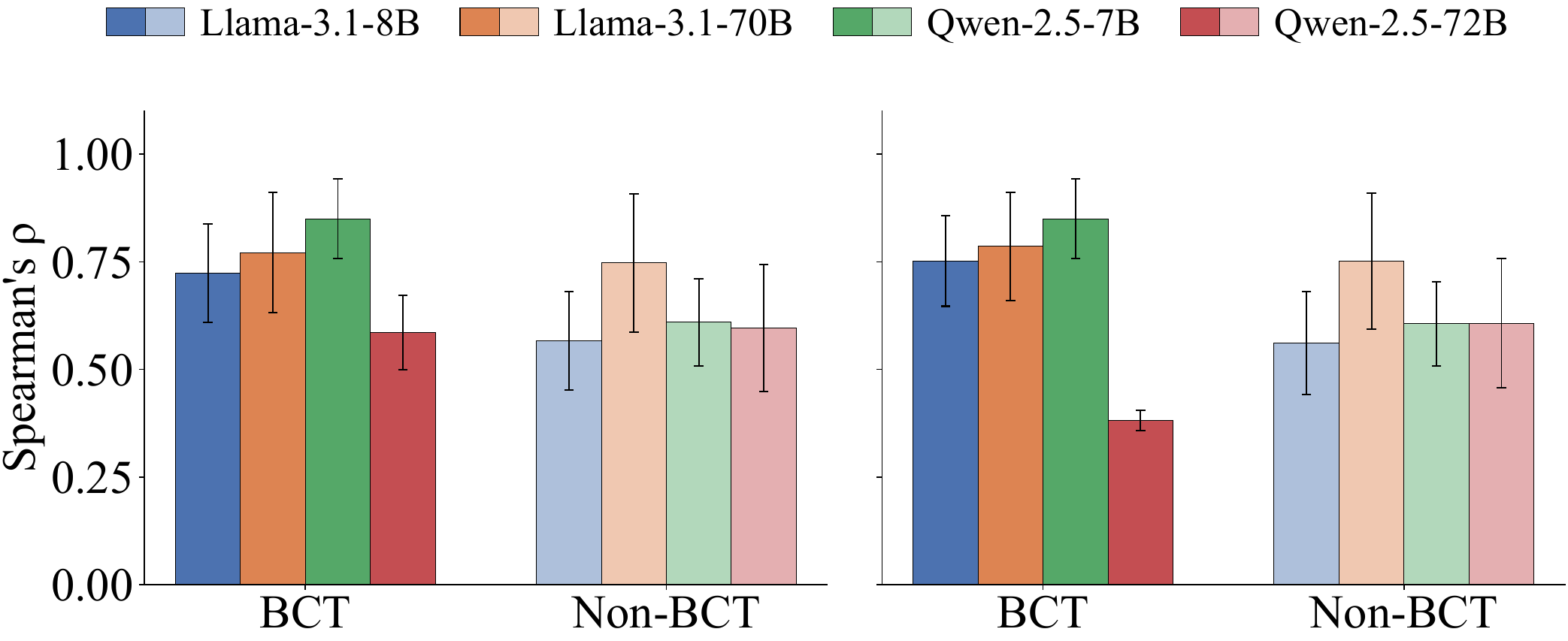}
\caption{Hue sorting on {\small \textsf{BrEn}}: mean Spearman's $\rho$ (5 runs) vs.\ CAM16-UCS (left) and Procrustes-aligned MDS (right). Error bars: SE.}
\label{fig:sorting_be}
\end{figure}

Figure~\ref{fig:sorting_be} shows
that most models sort BCTs
more accurately than non-BCTs, with
mean $\rho$ ranging from $.586$ to
$.850$ for BCTs and from $.566$ to
$.748$ for non-BCTs. This broadly mirrors the greater
circular stability of BCTs in the
hidden-state analysis, although
run-to-run variability indicates sensitivity
to list order and stochastic decoding.

For most models,
sorting performance tracks their recovered
MDS geometry. However,
Qwen-2.5-72B BCT sorting aligns
more strongly with the CAM16-UCS reference
than with its Procrustes-aligned MDS
geometry ($\rho_{\mathrm{ref}}\!=\!.586$
vs.\ $\rho_{\mathrm{MDS}}\!=\!.381$).
This suggests that
prompted hue sorting and hidden-state
geometry provide complementary %
evidence about model colour structure
\citep{kawakita2024gromov,marjieh2024large}.
In {\small \textsf{Es}} and {\small \textsf{Fr}}, mean hue-sorting $\rho$ ranges from $.462$ to $1.000$ for BCTs and from $.301$ to $.716$ for non-BCTs, showing that the output-level BCT advantage is not restricted to {\small \textsf{BrEn}}
(\S\ref{app:sorting_extension}).

\section{Conclusion}
We asked whether the hidden-state geometry of instruction-tuned large language models recovers human colour-naming geometry, across three languages and beyond basic colour terms. 
Upper-layer hidden-state geometry 
partially recovers human colour-naming geometry across models, scales, and languages. Non-basic colour terms generally show weaker global
geometric alignment and less stable circular ordering,
while often preserving relative hue-distance structure.

Colour is a domain whose categorical
structure is richly encoded in
language. Our findings suggest that
this textual signal allows LLMs to
partially recover hue geometry without
direct sensory grounding. This does not
show that LLMs encode perceptual colour space
as humans do: the perceptual grounding lies in
the human reference, and models may instead
recover structured linguistic regularities
produced by visually grounded speakers. This
refines the grounding debate
\citep{bender2020climbing}: such recovery
may depend on how richly language encodes perceptual
structure.
Lexical-neighbourhood aggregation offers a
practical probe of colour-naming
geometry in generative LLMs. 

\section*{Limitations}

(1) Our base-model comparison covers only Llama-3.1-8B and {\small \textsf{BrEn}} and uses different prompt formats, limiting conclusions about instruction tuning and generality.
(2) The multilingual datasets come from one project; independent validation covers only BCT hue reconstruction.
(3) We analyse indispensable terms, not subjective or marketing-oriented labels.
(4) Centroid aggregation obscures variation among lexical neighbours, and generation quality varies across models and languages. Generated neighbours are used verbatim, including a few degenerate outputs, and the French in-context example contains English names (\textit{teal}, \textit{aqua}).
(5) Our controls establish colour-term, but not domain specificity; comparison with another circular perceptual domain, such as musical pitch class \citep{krumhansl2001cognitive}, remains future work.
(6) We evaluate Llama-3.1 and Qwen-2.5 because NDIF \citep{fiotto2024nnsight} hosts these families with the layer-wise hidden-state access our method requires. Results are consistent across two families, two scales, and three languages, but this supports robustness across the models tested, not generalisation to all current LLMs; newer model families remain to be evaluated.
(7) We reconstruct only hue; lightness and chroma are not modelled, so terms distinguished mainly by lightness (e.g., brown and orange) can collapse in the chromatic plane.
(8) Google Books Ngram frequency is only a proxy for model exposure, so the frequency analysis is correlational and exploratory.

\section*{Ethics Considerations}

This study uses publicly available open-weight language models and anonymised colour-naming data \citep{mylonas2010online,mylonas2026colour}. The {\small \textsf{BrEn}} and {\small \textsf{Fr}} datasets were previously published; the {\small \textsf{Es}} dataset was obtained through a data-sharing agreement with the ColorNaming project and will be released with a separate publication. Our replication code, the derived Spanish lexicon and the human similarity matrices for all three languages are available via the project page (\url{https://rafiquea03.github.io/words-to-hues}). We collected no new human-participant or sensitive data. 

The study introduces no sensitive applications or new dual-use capabilities. Nonetheless, extensions to under-resourced languages should account for biases from sparse or uneven colour-naming data.

\section*{Acknowledgements}

We thank the National Deep Inference Fabric (NDIF) for their kind provision of compute resources, which made the layer-wise hidden-state extraction in this work possible. This work was supported in part by the Leverhulme Trust Research Project Grant \emph{Cones to Words} (RPG-2024-096).

\bibliography{words-to-hues}

\clearpage

\appendix

\input{appendix}

\end{document}

%% file: appendix.tex
\section{Prompts} 
\label{apx:prompts}

All instruction-tuned model prompts followed a shared
cross-lingual template consisting of
(\emph{i}) a task instruction,
(\emph{ii}) a constrained output format,
(\emph{iii}) one in-context example,
and (\emph{iv}) a final query
containing the target colour term.
The placeholder \texttt{\{colour\}}
was replaced with the probed
term in the corresponding language.
Figure~\ref{fig:prompts} presents the
complete prompt contexts and
query templates.

For the behavioural hue-sorting
task, models were instructed to
arrange colour names
in circular hue order around
a designated anchor term.
The candidate list was randomly
shuffled for each run.
The anchor colour 
$c_\mathrm{anchor}$
served as both the starting
and ending point of the
circular sequence.
Spanish and French (\S\ref{app:sorting_extension}) used direct translations of this prompt.
Figure~\ref{fig:sorting_prompt} shows
the full prompt template used
for the sorting experiments.

\begin{figure*}[tbp]
\centering
\small
\setlength{\fboxsep}{6pt}
\begin{minipage}[t]{0.32\textwidth}
\fbox{%
\begin{minipage}[t]{0.95\linewidth}
\raggedright
\textbf{\textit{Context:}}
Your task is to identify
synonym colour names in British English.
I will give you one colour
name at a time. You must
provide five synonym colour names.

\medskip
\textbf{Format:}
\texttt{sourcecolour - synonym1, synonym2,}
\texttt{synonym3, synonym4, synonym5}

\medskip
\textbf{Example:}
\texttt{cyan - turquoise, teal, aqua,}
\texttt{sky\_blue, light\_blue}

\medskip
\textbf{CRITICAL:} No additional text,
explanations, or repeated colours. All
five synonyms must be different words.

\medskip
\textbf{\textit{Prompt:}}
What are the synonym colours
for \texttt{\{colour\}}?

Provide exactly:

\texttt{\{colour\} - synonym1, synonym2,}
\texttt{synonym3, synonym4, synonym5}
\newline
\newline
\end{minipage}}
\subcaption*{(a) British English}
\end{minipage}
\hfill
\begin{minipage}[t]{0.32\textwidth}
\fbox{%
\begin{minipage}[t]{0.95\linewidth}
\raggedright

\textbf{\textit{Context:}}
Votre tâche est d'identifier
des noms de couleurs synonymes
en français. Je vous donnerai
un nom de couleur à la
fois. Vous devez fournir cinq
noms de couleurs synonymes.

\medskip
\textbf{Format:}
\texttt{couleur\_source - synonyme1,}
\texttt{synonyme2, synonyme3, synonyme4,}
\texttt{synonyme5}

\medskip
\textbf{Exemple:}
\texttt{cyan - turquoise, teal, aqua,}
\texttt{bleu\_ciel, bleu\_clair}

\medskip
\textbf{CRITIQUE :} Aucun texte
supplémentaire, explication ou couleur répétée.
Les cinq synonymes doivent être des
mots différents.

\medskip
\textbf{\textit{Prompt:}}
Quels sont les synonymes de
couleur pour \texttt{\{colour\}}?

Fournissez exactement :

\texttt{\{colour\} - synonyme1, synonyme2,}
\texttt{synonyme3, synonyme4, synonyme5}
\newline
\end{minipage}}
\subcaption*{(b) French}
\end{minipage}
\hfill
\begin{minipage}[t]{0.32\textwidth}
\fbox{%
\begin{minipage}[t]{0.95\linewidth}
\raggedright
\textbf{\textit{Context:}}
Tu tarea es identificar nombres
de colores sinónimos en español.
Te daré un nombre de color
a la vez. Debes proporcionar
cinco nombres de colores sinónimos.

\medskip
\textbf{Formato:}
\texttt{colorbase - sinonimo1, sinonimo2,}
\texttt{sinonimo3, sinonimo4, sinonimo5}

\medskip
\textbf{Ejemplo:}
\texttt{cian - turquesa, aguamarina,}
\texttt{azul\_cielo, celeste, azul\_claro}

\medskip
\textbf{CRÍTICO:} Sin texto adicional,
explicaciones ni colores repetidos. Los
cinco sinónimos deben ser palabras diferentes.

\medskip
\textbf{\textit{Prompt:}}
¿Cuáles son los colores sinónimos
de \texttt{\{colour\}}?

Proporciona exactamente:

\texttt{\{colour\} - sinonimo1, sinonimo2,}
\texttt{sinonimo3, sinonimo4, sinonimo5}
\end{minipage}}
\subcaption*{(c) Spanish}
\end{minipage}
\caption{Lexical-neighbour generation prompt templates
used for the three language conditions:
(a) British English, (b) French, and
(c) Spanish. Each template contains the
same experimental structure: task instruction,
output constraint, one in-context example,
and target-colour query. The placeholder
\texttt{\{colour\}} was replaced by the
colour term probed in the corresponding
language.}
\label{fig:prompts}
\end{figure*}

\begin{figure}[t]
\centering
\small
\setlength{\fboxsep}{6pt}
\fbox{%
\begin{minipage}{0.95\linewidth}
\raggedright
\textit{\textbf{Context:}}
Your task is to sort the
colour names in British English
according to their hue angles.
I will give you a list
of colour names. You must
sort them on the hue circle.

\medskip
\textbf{Example:}
\texttt{Q: Sort these colours in circular}
\texttt{hue order starting and ending at}
\texttt{crimson: [gold, amber, crimson]}

\texttt{A: crimson, amber, gold, crimson}

\medskip
\textbf{CRITICAL:} No additional text
or explanations. Return only a
comma-separated list of hue-sorted colour
names.

\medskip
\textit{\textbf{Prompt:}}
Sort these colours in circular
hue order, starting and ending
at $c_\mathrm{anchor}$:
$[c_1, c_2, \ldots]$.
\end{minipage}}
\caption{Prompt template for the 
hue-sorting task.
Models sorted a randomly shuffled list
of colour names into circular hue
order, starting and ending at the
anchor colour $c_\mathrm{anchor}$.}
\label{fig:sorting_prompt}
\end{figure}

\section{Effect of \texorpdfstring{Neighbour}{Neighbour} Count on RSA Performance}
\label{app:synonym_count}

We assess whether using $k\!=\!5$
generated lexical neighbours per colour term affects
alignment results.

\begin{figure}[t]
    \centering
    \includegraphics[width=0.6\linewidth]{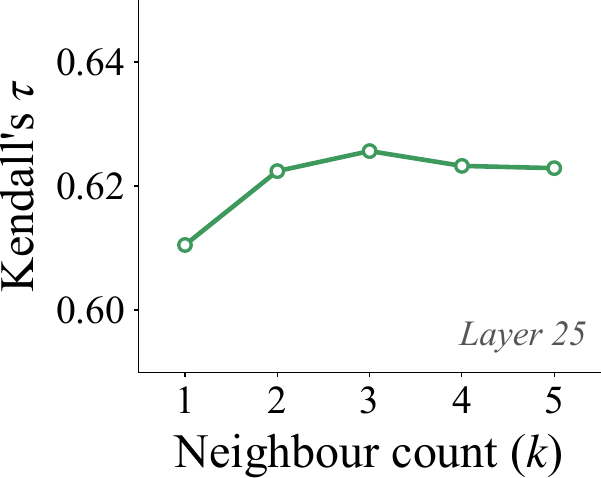}
    \caption{Effect of neighbour count on RSA
alignment. Kendall's $\tau$ is evaluated
at layer~25 of Llama-3.1-8B on
{\small \textsf{BrEn}}. Representations are
cumulative in generation order: $k=i$
averages the first $i$ generated neighbours.
Values use run-pooled centroids (\S\ref{sec:rsa_method}); SD across the five
seeds $<0.005$ for all $k$.}
    \label{fig:synonym_count}
\end{figure}

For each colour term, the model generates
five lexical neighbours in sequence (e.g.,
\textit{green} $\rightarrow$ \textit{emerald},
\textit{olive}, \textit{lime}, \textit{sage},
\textit{verdant}). We then construct cumulative
colour-term representations: $k\!=\!1$ uses
only the first neighbour, $k\!=\!2$ averages
the first two neighbours, and so on
up to $k\!=\!5$. This preserves the
model's generation order rather than imposing
an external ranking. Figure~\ref{fig:synonym_count}
shows Kendall's $\tau$ as a function
of $k$ for Llama-3.1-8B-Instruct on
{\small \textsf{BrEn}}, evaluated at
layer~25, the peak layer in the
main RSA analysis (Figure~\ref{fig:rsa_all}).

Alignment increases from $k\!=\!1$ to
$k\!=\!3$ and then plateaus through $k\!=\!5$.
Variability across the five random seeds
is small (SD $<\!0.005$ for all $k$),
indicating that the pattern is robust
to generation noise. Thus, using five
neighbours captures the plateau in RSA alignment
while keeping generation short and controlled.
The peak layer remains layer~25 for
all $k\!\geq\!2$ (layer~28 for $k\!=\!1$), suggesting that best-layer
selection is not driven by neighbour count.

\section{Generated Colour-Name Lexicons}
\label{overlap}

We report the colour names generated by each model for each language after prompting with the corresponding indispensable colour lexicon in Tables~\ref{tab:appendix_synonyms_be_1}--\ref{tab:appendix_synonyms_fr_5}. Each table lists all unique colour names generated across models, with a \checkmark indicating which models produced each name. Compound colour names are common across all three languages, with 92, 244, and 221 compound forms in British English, Spanish, and French, respectively. In Spanish and French, lightness modifiers (\textit{claro}/\textit{oscuro} and \textit{clair}/\textit{fonc\'{e}}) are among the most frequent tokens, suggesting that models systematically expanded basic colour terms through lightness variation. Counting lightness and saturation modifiers across the generated lexicons, $7.6\%$ of generated neighbours carry such a modifier in British English, $15.4\%$ in Spanish, and $15.2\%$ in French. Their relation to hue reconstruction is discussed in \S\ref{sec:mds_results}. Names are listed after normalisation, including a few degenerate outputs (e.g., truncated tokens or an API error string), mostly from Qwen-2.5-7B in Spanish. 

We then quantify lexical overlap between these model-generated lexicons and human colour-naming responses by comparing model-generated neighbour sets with colour names recorded in the human naming data~\citep{mylonas2010online}. For each model, we extract generated colour names from the raw model generations and normalise both model and human colour names using a common pipeline: Unicode NFC normalisation, punctuation removal, whitespace collapsing, and lowercasing. 

For Spanish and French, we additionally strip diacritics before comparison (e.g.\ \textit{marr\'{o}n} $\rightarrow$ \textit{marron}) to avoid mismatches from inconsistent accent encoding across sources. A name is considered a match if it appears in both the model-generated neighbour set and the human naming data after normalisation. 

\begin{figure}[t]
    \centering
    \includegraphics[width=\linewidth]{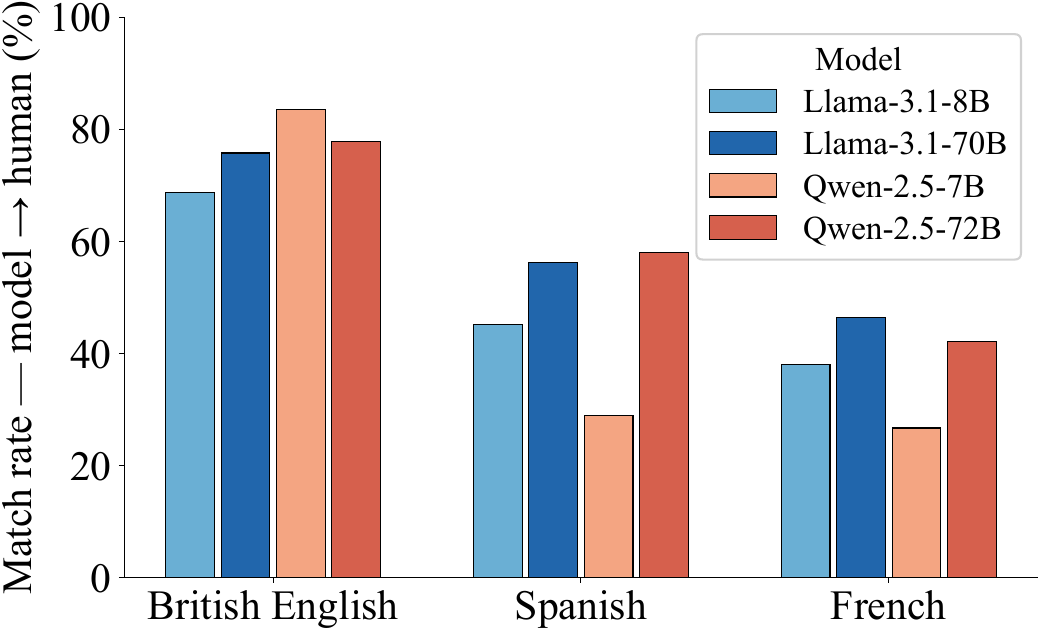}
    \caption{Model-to-human colour-name
match rate by language and model.
Bars show the percentage of unique
model-generated colour names that also
appear in the human naming data
after normalisation.}
    \label{fig:synonym_match}
\end{figure}

Figure~\ref{fig:synonym_match} reports the model-to-human match rate: the proportion of unique model-generated colour names that also appear in the human data, broken down by language and model. British English shows the highest overlap across models (69--84\%). Match rates are lower for Spanish (29--58\%) and French (27--47\%), suggesting more limited coverage of non-English colour vocabulary in model outputs.

\section{Direct-Term RSA Baselines}
\label{app:direct_term_baseline}

\begin{figure*}[tbp]
    \centering
    \includegraphics[width=0.9\textwidth]
    {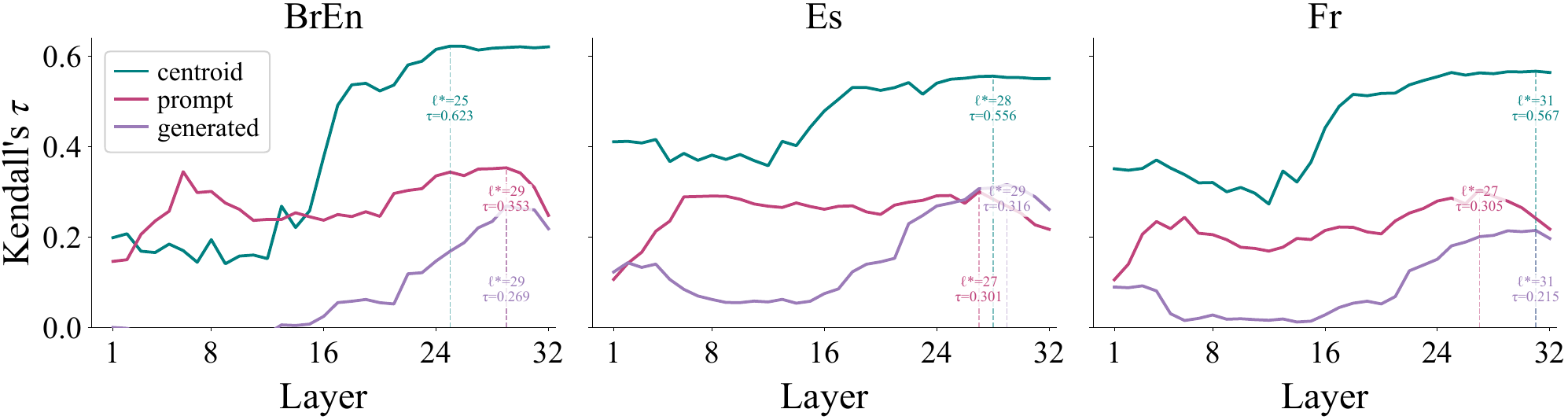}
    \caption{Direct-term RSA baselines for
Llama-3.1-8B on {\small \textsf{BrEn}}, {\small \textsf{Es}} and {\small \textsf{Fr}}.
\emph{Centroid} is the lexical-neighbourhood
centroid used in the main analysis.
\emph{Prompt target} uses the target colour
term in the input prompt, before generation.
\emph{Generated target} uses the repeated
target colour term in the model output.}
    \label{fig:direct_term_baseline}
\end{figure*}

We assess whether RSA alignment is driven by lexical-neighbourhood aggregation by comparing the \emph{centroid} representation with two direct-term baselines: (\emph{i}) the \emph{prompt target}, which uses the hidden state of the target colour term in the input prompt, before neighbour generation; and (\emph{ii}) the \emph{generated target}, which uses the hidden state of the repeated target colour term in the model output. Figure~\ref{fig:direct_term_baseline} shows the per-layer RSA results for {\small \textsf{BrEn}}, {\small \textsf{Es}}, and {\small \textsf{Fr}} using Llama-3.1-8B.

Direct-term baselines exhibit weaker and less stable alignment than the centroid across all three languages. In {\small \textsf{BrEn}}, the prompt target peaks at layer~29 ($\tau\!=\!.353$) and the generated target at layer~29 ($\tau\!=\!.269$), whereas the centroid peaks at layer~25 ($\tau\!=\!.623$). 
The same pattern holds for {\small \textsf{Es}} (centroid: layer~28, $\tau\!=\!.556$; prompt target: layer~27, $\tau\!=\!.301$; generated target: layer~29, $\tau\!=\!.316$) and {\small \textsf{Fr}} (centroid: layer~31, $\tau\!=\!.567$; prompt target: layer~27, $\tau\!=\!.305$; generated target: layer~31, $\tau\!=\!.215$). 

Thus, colour-semantic structure is present in direct target-term states across languages, but lexical-neighbourhood aggregation yields stronger colour-category geometry in all three cases.

\section{Median vs.\ Mean \texorpdfstring{Neighbour}{Neighbour} Aggregation}
\label{app:median_aggregation}

Each per-run centroid is formed by taking the component-wise mean of the five generated-name vectors. We test sensitivity to
this aggregation choice
 by replacing the
within-run mean with the component-wise
median, and average the resulting per-run centroids across runs. We evaluate Llama-3.1-8B-Instruct on
{\small \textsf{BrEn}}.

Peak RSA is nearly identical:
the median-based centroid reaches
$\tau\!=\!.619$ at $\ell^*\!=\!25$,
compared with
$\tau\!=\!.623$ at the same layer for
mean aggregation, whether mean centroids are pooled by neighbour (\S\ref{sec:rsa_method}) or by run. The difference 
of $.004$ is comparable to the
reported
run-to-run variability (SD $<.005$;
\S\ref{app:synonym_count}). 
Thus, for
this model and language, RSA is robust
to mean-versus-median aggregation.

\section{Individual \texorpdfstring{Neighbour-Position}{Neighbour-Position} Analysis}
\label{app:synonym_position}

The neighbour-count analysis
(\S\ref{app:synonym_count}) 
constructs
cumulative representations in generation
order. This leaves open whether one
generation position yields disproportionately
strong alignment or whether averaging
merely smooths the representations.
We test this by representing each colour
using only one generated-name position
(first through fifth), with all other
steps unchanged. We evaluate
Llama-3.1-8B-Instruct on
{\small \textsf{BrEn}} at layer~25.

RSA varies little across positions:
$\tau\!=\!.610$, $.599$, $.602$, $.599$,
and $.607$, respectively. Each value is
close to but below the five-name result
($\tau\!=\!.623$ at $\ell^*\!=\!25$;
Figure~\ref{fig:synonym_count}). No individual
position yields disproportionately strong
alignment. The modest improvement from
averaging
(Figure~\ref{fig:synonym_count}) 
is therefore
consistent with noise reduction rather
than reliance on a privileged position
or oversmoothing.

\section{Robustness to Similarity Measures and RSA Statistic}
\label{app:robustness}

The human and model similarity measures differ
in form because they apply to different data
types: the human matrix compares colour-naming
probability distributions
($1-\sqrt{\mathrm{JSD}}$; \S\ref{sec:rsa_method}),
whereas the model RSM compares continuous
hidden-state vectors. We test robustness to
alternative choices on both sides. Together with
the correspondence controls (\S\ref{app:controls}),
which test whether alignment depends on the
correct colour-term mapping rather than on metric
choice, these analyses address robustness from
complementary directions.

\paragraph{Model side.}
We re-ran the full RSA pipeline with cosine
similarity in place of Pearson correlation, with
all other steps unchanged, across all four models,
three languages, and both raw and mean-centred
conditions. In the reported mean-centred
condition, the maximum absolute change in peak
$\tau$ across the 12 model--language combinations
is $.000109$, and the peak layer is unchanged in
every case (Table~\ref{tab:cosine_pearson}). The
raw condition is similarly stable (max
$|\Delta\tau|\!=\!.000191$; peak layers unchanged).

\begin{table}[t]
\centering
\small
\begin{tabular}{llrrr}
\toprule
Lang. & Model & $\ell^*$ & Pearson $\tau$ & Cosine $\tau$ \\
\midrule
{\small \textsf{BrEn}} & Llama-3.1-8B  & 25 & .6227 & .6227 \\
{\small \textsf{BrEn}} & Llama-3.1-70B & 65 & .6361 & .6361 \\
{\small \textsf{BrEn}} & Qwen-2.5-7B   & 25 & .6105 & .6106 \\
{\small \textsf{BrEn}} & Qwen-2.5-72B  & 77 & .6263 & .6263 \\
\midrule
{\small \textsf{Es}}   & Llama-3.1-8B  & 28 & .5563 & .5563 \\
{\small \textsf{Es}}   & Llama-3.1-70B & 55 & .5784 & .5784 \\
{\small \textsf{Es}}   & Qwen-2.5-7B   & 25 & .5813 & .5812 \\
{\small \textsf{Es}}   & Qwen-2.5-72B  & 73 & .5941 & .5941 \\
\midrule
{\small \textsf{Fr}}   & Llama-3.1-8B  & 31 & .5672 & .5673 \\
{\small \textsf{Fr}}   & Llama-3.1-70B & 55 & .5450 & .5451 \\
{\small \textsf{Fr}}   & Qwen-2.5-7B   & 25 & .5209 & .5207 \\
{\small \textsf{Fr}}   & Qwen-2.5-72B  & 73 & .5696 & .5696 \\
\bottomrule
\end{tabular}
\caption{Peak RSA with Pearson versus cosine
similarity for the model RSM (mean-centred
condition). Values are shown to four decimals
so that the differences are visible.
Differences in the text are computed from unrounded values.}
\label{tab:cosine_pearson}
\end{table}

\paragraph{Human side and RSA statistic.}
For Llama-3.1-8B, we re-ran the pipeline with human
similarity defined as $1-\sqrt{\mathrm{JSD}}$
(reported), $1-\mathrm{JSD}$, and $1-H$, where
$H$ is the Hellinger distance between naming
distributions, crossed with Kendall's $\tau$
(reported) and Spearman's $\rho$ over the upper
triangles. All cells reuse the cached
lexical-neighbourhood centroids. Although the
magnitude of the statistic differs between
$\tau$ and $\rho$, the peak layer matches the
reported configuration in every cell of the
18-cell grid ($\ell^*\!=\!25$ {\small \textsf{BrEn}},
$28$ {\small \textsf{Es}}, $31$ {\small \textsf{Fr}}),
and {\small \textsf{BrEn}} exceeds both
{\small \textsf{Es}} and {\small \textsf{Fr}} in peak
alignment under every combination
(Table~\ref{tab:robustness_grid}).

\begin{table}[t]
\centering
\small
\resizebox{\columnwidth}{!}{%
\begin{tabular}{llrrr}
\toprule
Lang. & Human variant & Stat. & Peak value & $\ell^*$ \\
\midrule
{\small \textsf{BrEn}} & $1-\sqrt{\mathrm{JSD}}$ & Kendall's $\tau$  & .623 & 25 \\
{\small \textsf{BrEn}} & $1-\sqrt{\mathrm{JSD}}$ & Spearman's $\rho$ & .781 & 25 \\
{\small \textsf{BrEn}} & $1-\mathrm{JSD}$        & Kendall's $\tau$  & .623 & 25 \\
{\small \textsf{BrEn}} & $1-\mathrm{JSD}$        & Spearman's $\rho$ & .781 & 25 \\
{\small \textsf{BrEn}} & $1-H$                   & Kendall's $\tau$  & .621 & 25 \\
{\small \textsf{BrEn}} & $1-H$                   & Spearman's $\rho$ & .780 & 25 \\
\midrule
{\small \textsf{Es}}   & $1-\sqrt{\mathrm{JSD}}$ & Kendall's $\tau$  & .556 & 28 \\
{\small \textsf{Es}}   & $1-\sqrt{\mathrm{JSD}}$ & Spearman's $\rho$ & .702 & 28 \\
{\small \textsf{Es}}   & $1-\mathrm{JSD}$        & Kendall's $\tau$  & .556 & 28 \\
{\small \textsf{Es}}   & $1-\mathrm{JSD}$        & Spearman's $\rho$ & .702 & 28 \\
{\small \textsf{Es}}   & $1-H$                   & Kendall's $\tau$  & .556 & 28 \\
{\small \textsf{Es}}   & $1-H$                   & Spearman's $\rho$ & .701 & 28 \\
\midrule
{\small \textsf{Fr}}   & $1-\sqrt{\mathrm{JSD}}$ & Kendall's $\tau$  & .567 & 31 \\
{\small \textsf{Fr}}   & $1-\sqrt{\mathrm{JSD}}$ & Spearman's $\rho$ & .735 & 31 \\
{\small \textsf{Fr}}   & $1-\mathrm{JSD}$        & Kendall's $\tau$  & .567 & 31 \\
{\small \textsf{Fr}}   & $1-\mathrm{JSD}$        & Spearman's $\rho$ & .735 & 31 \\
{\small \textsf{Fr}}   & $1-H$                   & Kendall's $\tau$  & .564 & 31 \\
{\small \textsf{Fr}}   & $1-H$                   & Spearman's $\rho$ & .732 & 31 \\
\bottomrule
\end{tabular}}
\caption{Full 18-cell robustness grid for Llama-3.1-8B: peak layer-wise alignment ($\ell^*$) and peak value, crossing three human-similarity definitions with two rank-correlation statistics. $\ell^*$ matches the reported configuration ($25$/$28$/$31$) in every cell, and {\small \textsf{BrEn}} exceeds {\small \textsf{Es}} and {\small \textsf{Fr}} throughout. $1-\mathrm{JSD}$ and $1-\sqrt{\mathrm{JSD}}$ are monotonically related, so their rank statistics coincide.}
\label{tab:robustness_grid}
\end{table}

\section{RSA Correspondence Controls}
\label{app:controls}

We use three controls to test whether RSA
alignment depends on the correct correspondence
between colours and model-derived representations:
(\emph{i}) label permutation breaks the
correspondence between human and model
similarity profiles while preserving
matrix structure (\S\ref{app:label permutation});
(\emph{ii}) cross-colour scrambling rebuilds
model representations using generated-name
vectors from other colours (\S\ref{app:rand syn}); and
(\emph{iii}) graded ablation progressively
restores correctly matched generated-name
vectors
(\S\ref{app:real content}).

\subsection{Label-Permutation Test}
\label{app:label permutation}

We fix each model's RSM at the selected
RSA layer and permute the
colour labels of the \emph{human} similarity
matrix, recomputing $\tau$ 
over $10{,}000$ permutations
\citep{kriegeskorte2008representational}.
This breaks colour correspondence while
preserving both matrices' structure. Across
all experiments (Figure~\ref{fig:rsa_all},
$\tau\!=\!.521$--$.636$), 
the observed $\tau$ 
exceeded all $10{,}000$ permuted
values
(null mean $\approx 0$, SD $.033$--$.037$;
$p\!=\!.0001$). Alignment therefore depends on
which colour matches which similarity
profile, not on generic matrix structure.

\subsection{Cross-Colour Scrambling}
\label{app:rand syn}

We rebuild each colour's centroid from
five generated-name vectors drawn from \emph{other}
colours, leaving the rest of the pipeline
unchanged. In every experiment, 
the observed $\tau$
exceeded all $1{,}000$ scrambled values
(null mean $.001$--$.004$,
SD $.032$--$.040$; $p\!\leq\!.001$).
Alignment therefore depends on assigning
generated names to their source colours.

\subsection{Graded Real-Content Ablation}
\label{app:real content}

For Llama-3.1-8B-Instruct on
{\small \textsf{BrEn}} at the selected RSA layer,
we build each centroid from $n$ correctly
matched generated-name vectors and $(5-n)$
vectors from other colours
($1{,}000$ iterations for
$n\in\{1,2,3,4\}$; $n\!=\!0$ is the
scrambled control and $n\!=\!5$ our method).
Mean $\tau$ rises monotonically:
$n\!=\!0$: $\approx 0$;
$n\!=\!1$: $.071$ (SD $.047$);
$n\!=\!2$: $.271$ (SD $.049$);
$n\!=\!3$: $.449$ (SD $.032$);
$n\!=\!4$: $.556$ (SD $.016$);
and $n\!=\!5$: $.623$. 
Variance also narrows from $n\!=\!3$ onward,
indicating gradual accumulation of correctly
matched content rather than reliance on a
single generated name.

\section{Static Embedding Baseline}
\label{app:static_baseline}

We test whether a conventional static
distributional representation captures the
same alignment as our method.
We construct RSMs from
300-dimensional fastText vectors for the
source colour terms in each language
\citep{bojanowski2017enriching}. Coverage is
complete for all three lexicons.

fastText representations yield
lower alignment ($\tau\!=\!.169$--$.236$)
than the
lexical-neighbourhood centroids
($\tau\!=\!.521$--$.636$) and are broadly
comparable to the weaker LLM direct-term
baselines ($\tau\!=\!.215$--$.353$;
\S\ref{app:direct_term_baseline}).
Thus, static source-term vectors do not
recover the human-derived similarity structure
to the same degree as lexical-neighbourhood
aggregation.

\section{Base Model Comparison: Does Instruction Tuning Inflate RSA Alignment?}
\label{app:base_model_comparison}

We test whether RSA alignment depends on
instruction tuning by comparing
Llama-3.1-8B-Instruct with its corresponding
base model, Llama-3.1-8B (base), on
{\small \textsf{BrEn}}. Both use the same
generation target and centroid-extraction
pipeline.
Because the base model does not follow
chat templates, however, it receives
a plain-text few-shot completion prompt
containing five colour--neighbour examples,
followed by the target colour and a dash.
The comparison therefore also differs in
prompt format.

\begin{figure}[t]
\centering
\includegraphics[width=0.65\linewidth]
{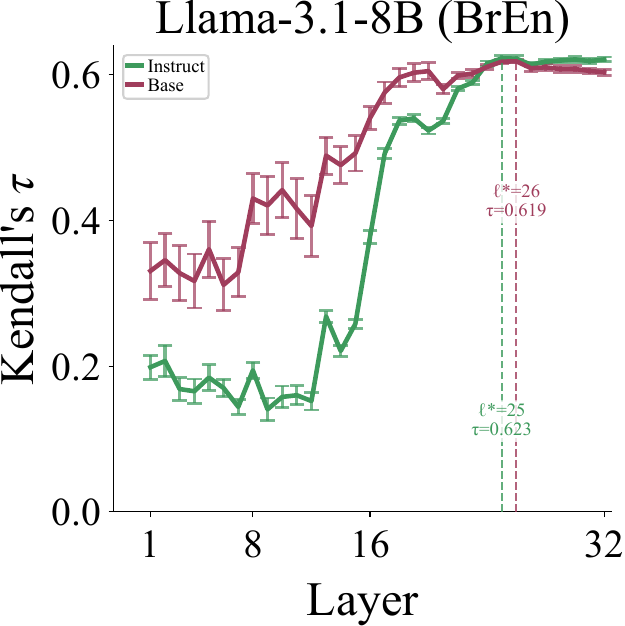}
\caption{Layer-wise RSA for Llama-3.1-8B (base) and Llama-3.1-8B-Instruct on
{\small \textsf{BrEn}}. Dashed lines mark
the best layer $\ell^{*}$; error bars show
$\pm 1$ SD across runs.}
\label{fig:rsa_base_vs_instruct}
\end{figure}

Figure~\ref{fig:rsa_base_vs_instruct} shows
the layer-wise RSA trajectories.
Peak alignment is comparable:
the base model reaches $\tau\!=\!.619$ at
$\ell^*\!=\!26$, versus $\tau\!=\!.623$ at
$\ell^*\!=\!25$ for the instruction-tuned model.
The
difference of $.004$ is comparable to the
run-to-run variability of the
instruction-tuned model (SD $<.005$;
\S\ref{app:synonym_count}).
Despite the
prompt difference, the comparable peaks
suggest that instruction tuning is not the
primary source of RSA alignment and that
substantial alignment is already present
in the base model.

\section{Hue-Reconstruction Supplements}
\label{app:hue_supplements}

We supplement our
hue-reconstruction analysis in four ways:
(\emph{i}) synthetic controls calibrate the
geometry-recovery pipeline against circular and
non-circular structures 
(\S\ref{app:synthetic circle});
(\emph{ii}) additional displacement plots extend
the visual analysis to {\small \textsf{Es}} and
{\small \textsf{Fr}} 
(\S\ref{app:circular_drift_extension});
(\emph{iii}) per-colour residuals identify where
local reconstruction errors occur
(\S\ref{app:procrustes_residuals}); and
(\emph{iv}) comparison with an independently
collected German colour-naming dataset tests generalisation
beyond the original reference geometry 
(\S\ref{app:german_validation}).

\subsection{Synthetic Circle-Detector Calibration}
\label{app:synthetic circle}

We test whether
our hue geometry-recovery
pipeline distinguishes circular from
non-circular structure. 
We apply its geometric evaluation stages, with Euclidean input distances and two-dimensional MDS, to
synthetic point sets matched to the
{\small \textsf{BrEn}} chromatic lexicon
size ($N\!=\!29$, BCT and non-BCT terms combined): (\emph{i}) 
points on a circle plus Gaussian
noise; 
(\emph{ii})
points distributed uniformly 
in a square; 
(\emph{iii})
points along
a noisy line. 
The latter tests whether the pipeline 
mistakes
strong one-dimensional structure for
circularity.
Each set passes
through the same procedure: pairwise
Euclidean distances, MDS to 2D, Procrustes
alignment to the reference circle, and
a permutation test.

Across 30 draws, the noisy-circle 
control shows
low Procrustes disparity ($.026$), high
circular $\tau$ ($.881$), and 
significant alignment in every draw 
($p<.001$). 
Both non-circular
controls showed near-zero $\tau$ and
no significant alignment 
(mean $p\!=\!.45$--$.49$).
The noisy line's one-dimensional 
structure is nevertheless recovered 
separately (leading-axis
correlation $\approx 1.00$), showing
that
the pipeline rejects non-circular
structure rather than all structured geometry.

These controls validate the
geometry-recovery stage only; 
colour correspondence and
hidden-state extraction are assessed by the
permutation and scrambling controls above.
They do not establish domain specificity.
Testing a non-colour domain with circular
perceptual structure, such as musical pitch
class \citep{krumhansl2001cognitive}, remains
future work.

\subsection{Circular Hue Displacement for Spanish and French}
\label{app:circular_drift_extension}

\begin{figure*}[t]
\centering
\includegraphics[width=0.65\textwidth]
{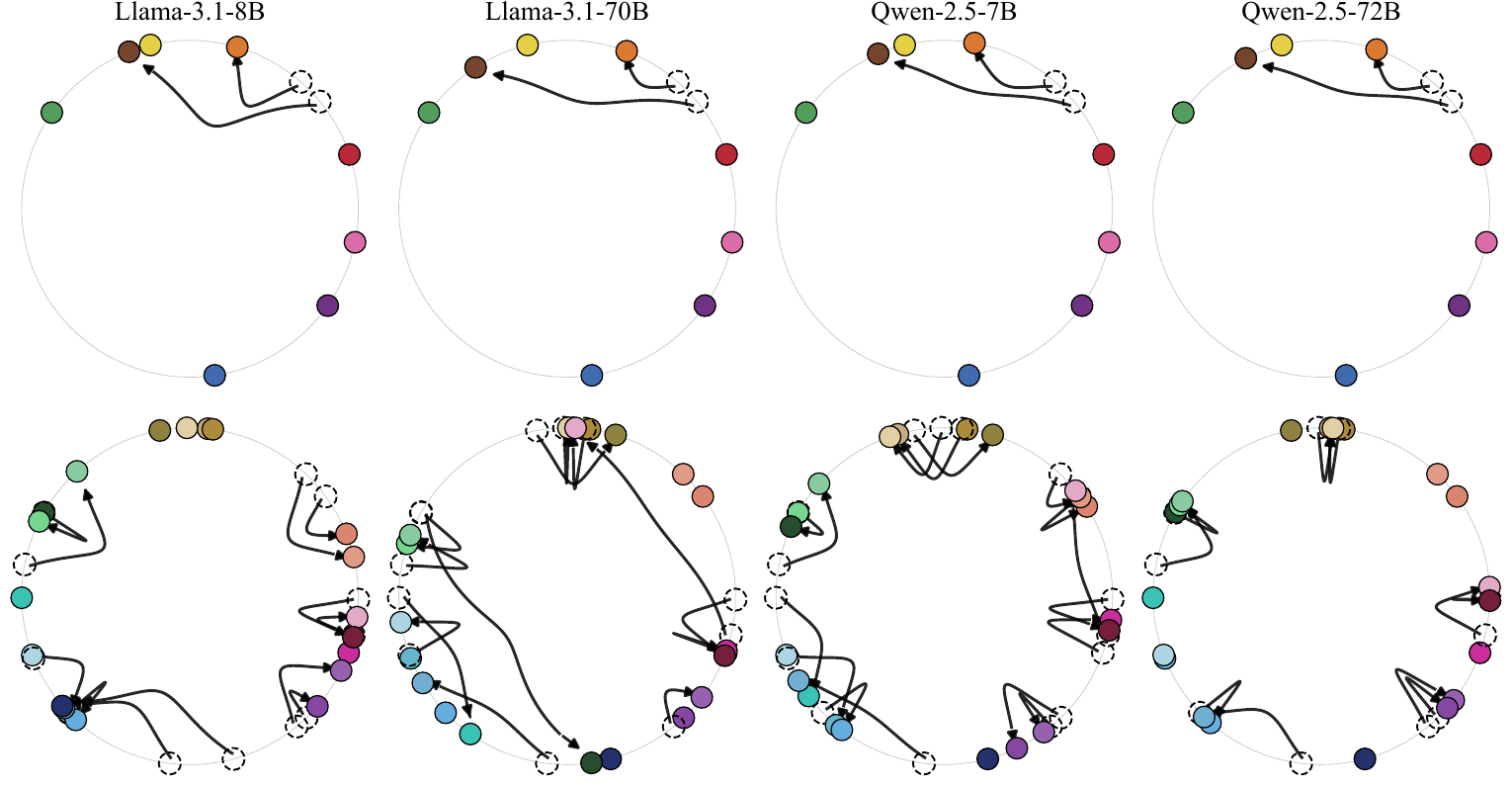}
\caption{Circular hue displacement for
{\small \textsf{Es}} (BCTs above
non-BCTs). Arrows show displacement from
reference to model-recovered hue positions
(Figure~\ref{fig:indispensable_wheels}).}
\label{fig:circular_drift_es_appendix}
\end{figure*}

\begin{figure*}[t]
\centering
\includegraphics[width=0.65\textwidth]
{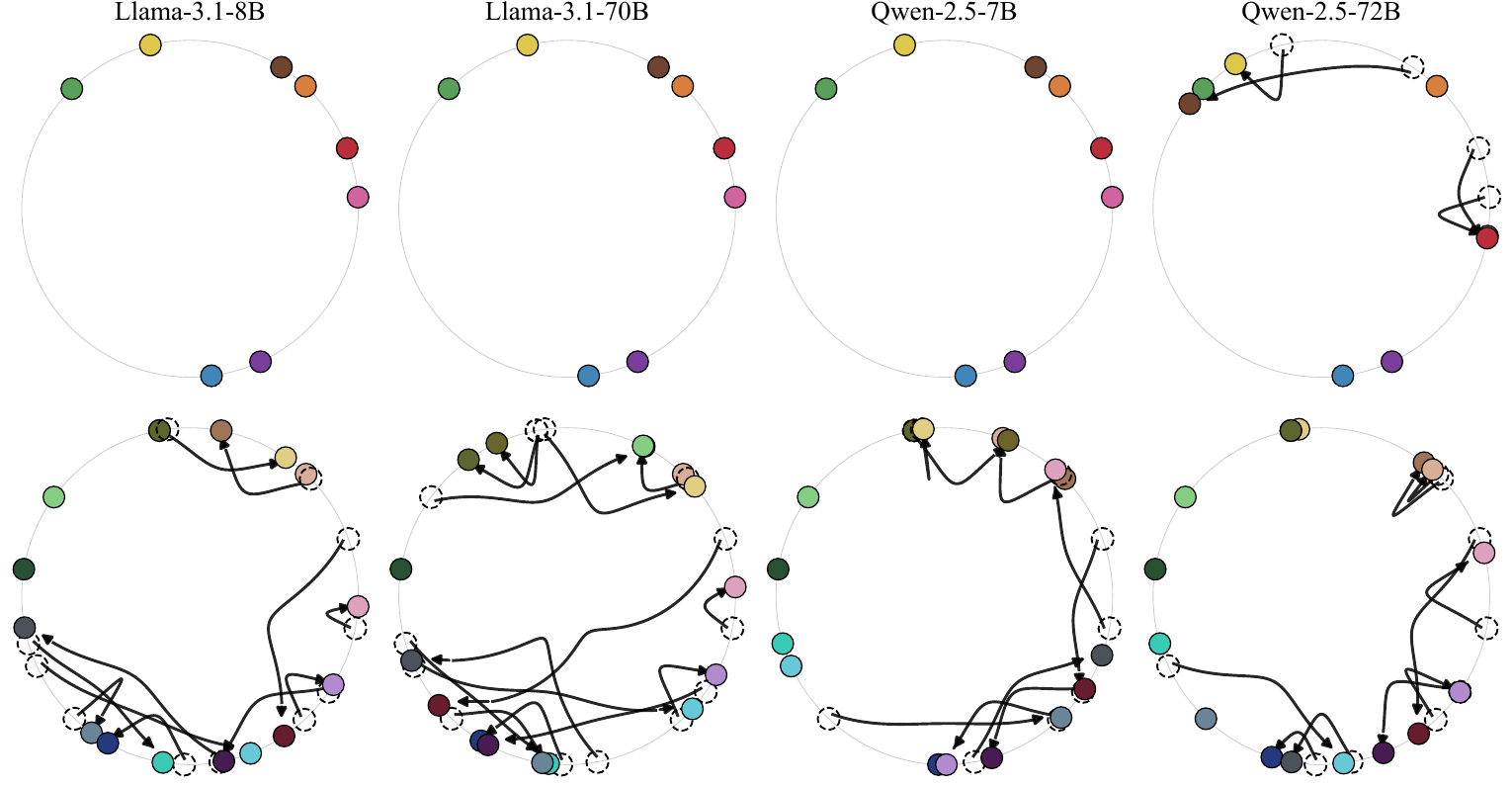}
\caption{Circular hue displacement for
{\small \textsf{Fr}} (BCTs above
non-BCTs). Arrows show displacement from
reference to model-recovered hue positions
(Figure~\ref{fig:indispensable_wheels}).}
\label{fig:circular_drift_fr_appendix}
\end{figure*}

Figure~\ref{fig:circular_drift_bren} shows
circular hue-rank drift 
across all evaluated models 
for {\small \textsf{BrEn}} only.
Figures~\ref{fig:circular_drift_es_appendix}
and~\ref{fig:circular_drift_fr_appendix} show
the corresponding results for {\small \textsf{Es}} and
{\small \textsf{Fr}}, using the same layout. 
The
underlying Procrustes disparity, hue
Kendall's $\tau$, and circular displacement
values are already reported in
Table~\ref{tab:mds_all}.

\subsection{Per-Colour Procrustes Residuals}
\label{app:procrustes_residuals}

\begin{figure*}[tbp]
\centering

\begin{subfigure}[t]{\textwidth}
\centering
\includegraphics[width=\linewidth]
{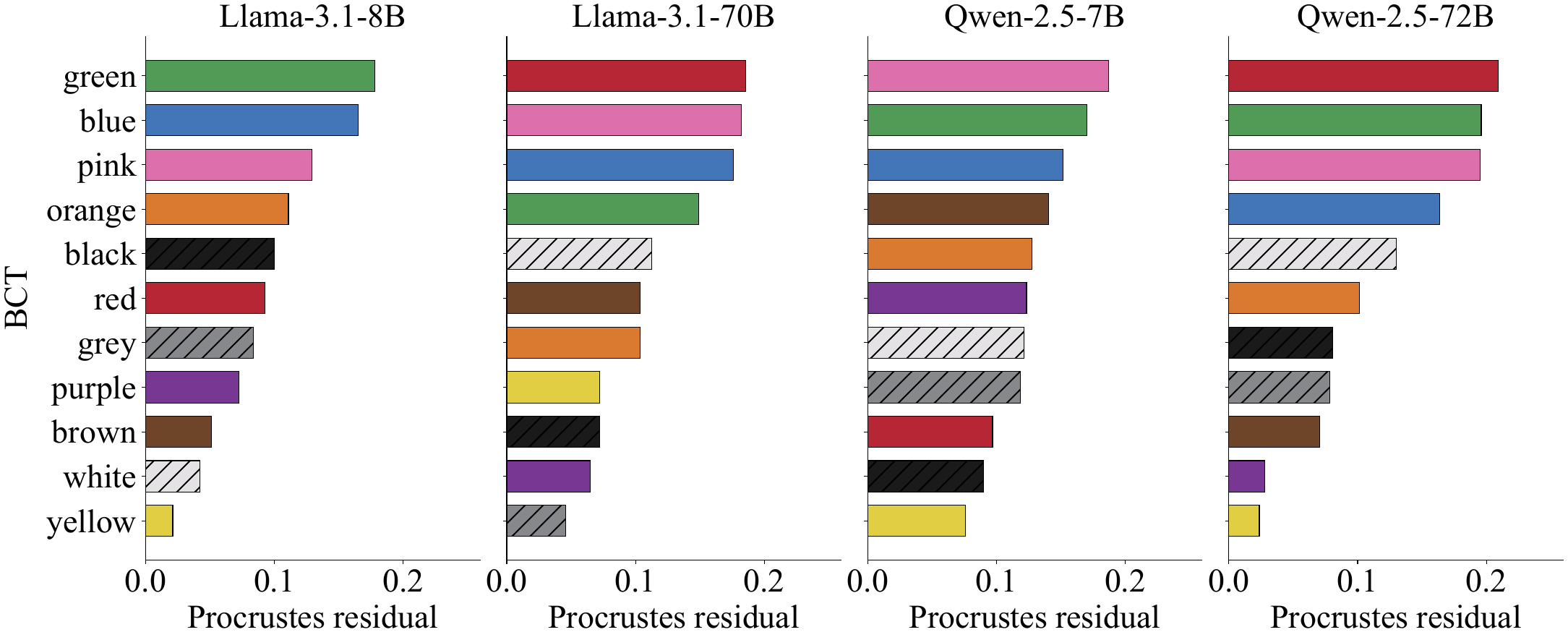}
\caption{BCT}
\label{fig:procrustes_be_bct}
\end{subfigure}

\medskip

\begin{subfigure}[t]{\textwidth}
\centering
\includegraphics[width=\linewidth]
{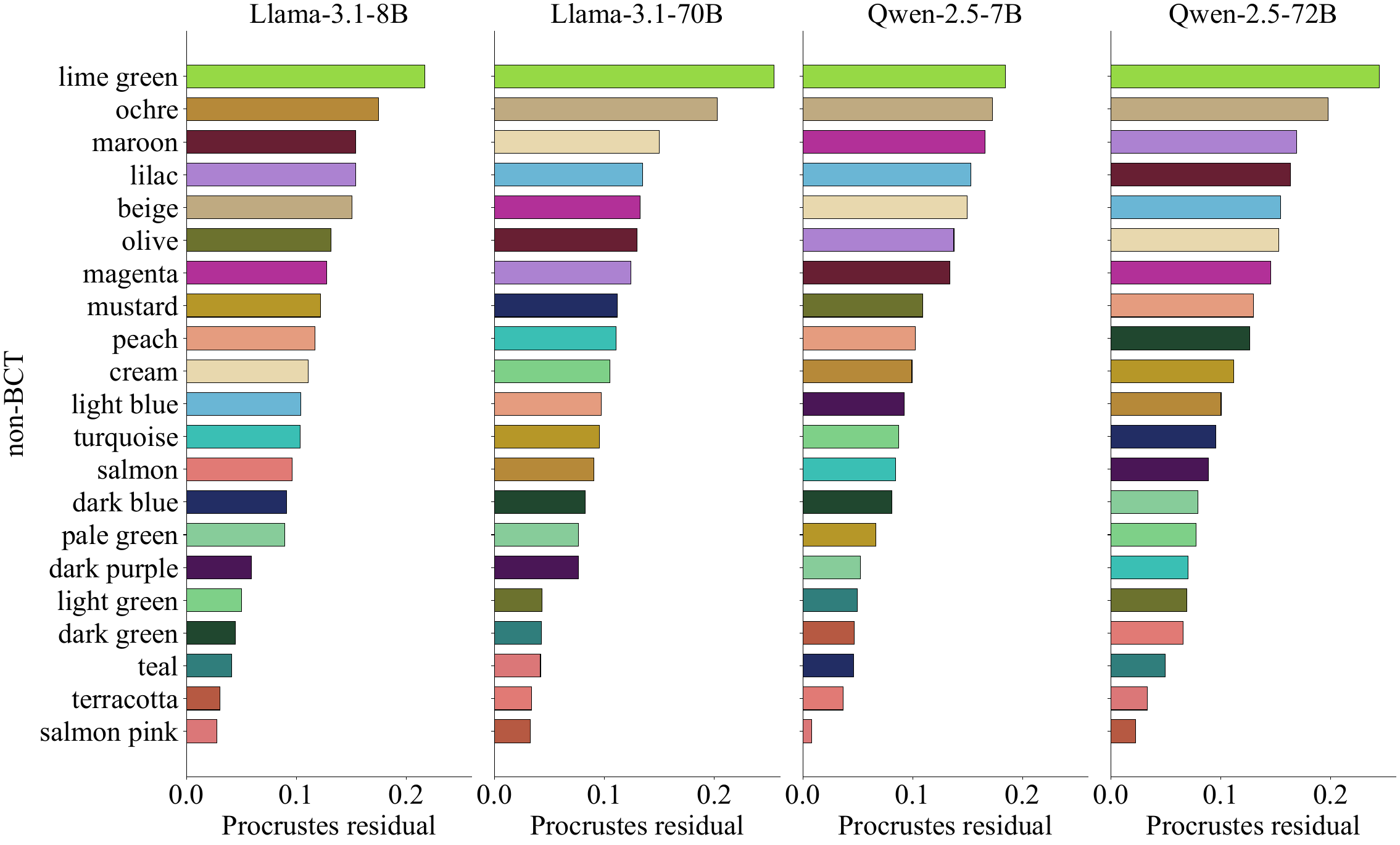}
\caption{Non-BCT}
\label{fig:procrustes_be_non_bct}
\end{subfigure}

\caption{Per-colour Procrustes residuals
for British English centroid representations
across four models. Panels show
(a) basic colour terms and
(b) non-basic colour terms.
Hatched bars mark achromatic terms
projected via the Nystr\"om extension.}
\label{fig:procrustes_be}
\end{figure*}

\begin{figure*}[tbp]
\centering

\begin{subfigure}[t]{\textwidth}
\centering
\includegraphics[width=\linewidth]
{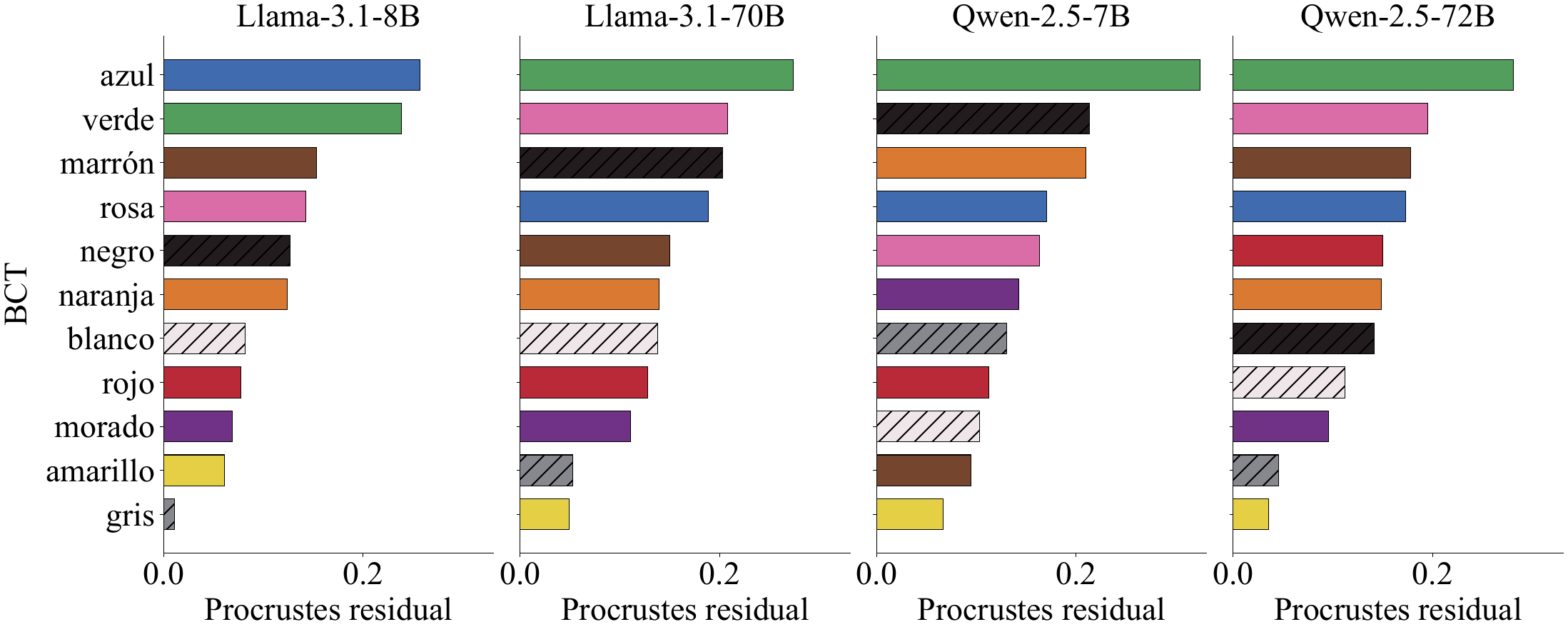}
\caption{BCT}
\label{fig:procrustes_es_bct}
\end{subfigure}

\medskip

\begin{subfigure}[t]{\textwidth}
\centering
\includegraphics[width=\linewidth]
{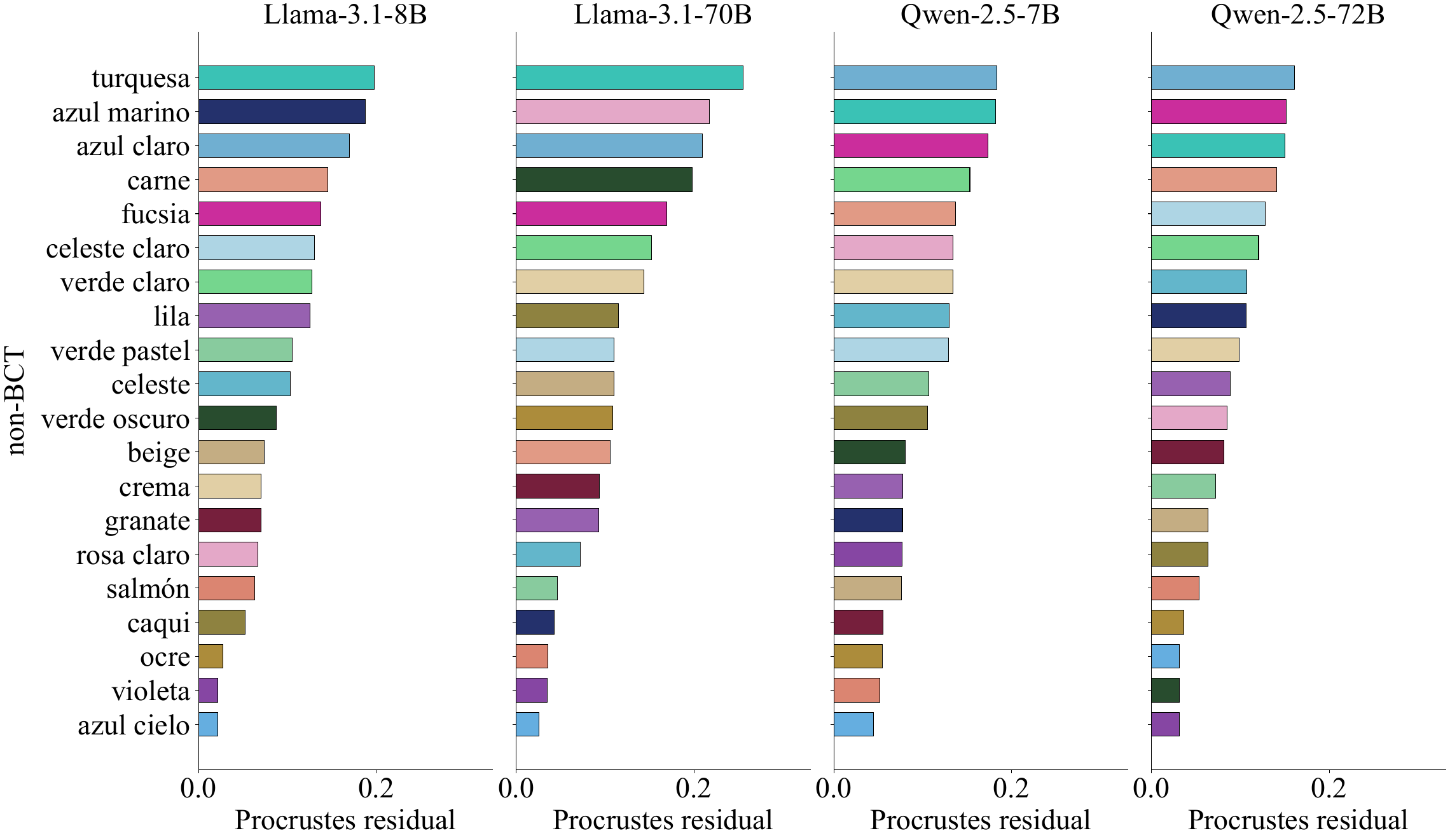}
\caption{Non-BCT}
\label{fig:procrustes_es_non_bct}
\end{subfigure}

\caption{Per-colour Procrustes residuals
for Spanish centroid representations
across four models. Panels show
(a) basic colour terms and
(b) non-basic colour terms.
Hatched bars mark 
achromatic terms
projected via the Nystr\"om extension.}
\label{fig:procrustes_es}
\end{figure*}

\begin{figure*}[tbp]
\centering

\begin{subfigure}[t]{\textwidth}
\centering
\includegraphics[width=\linewidth]
{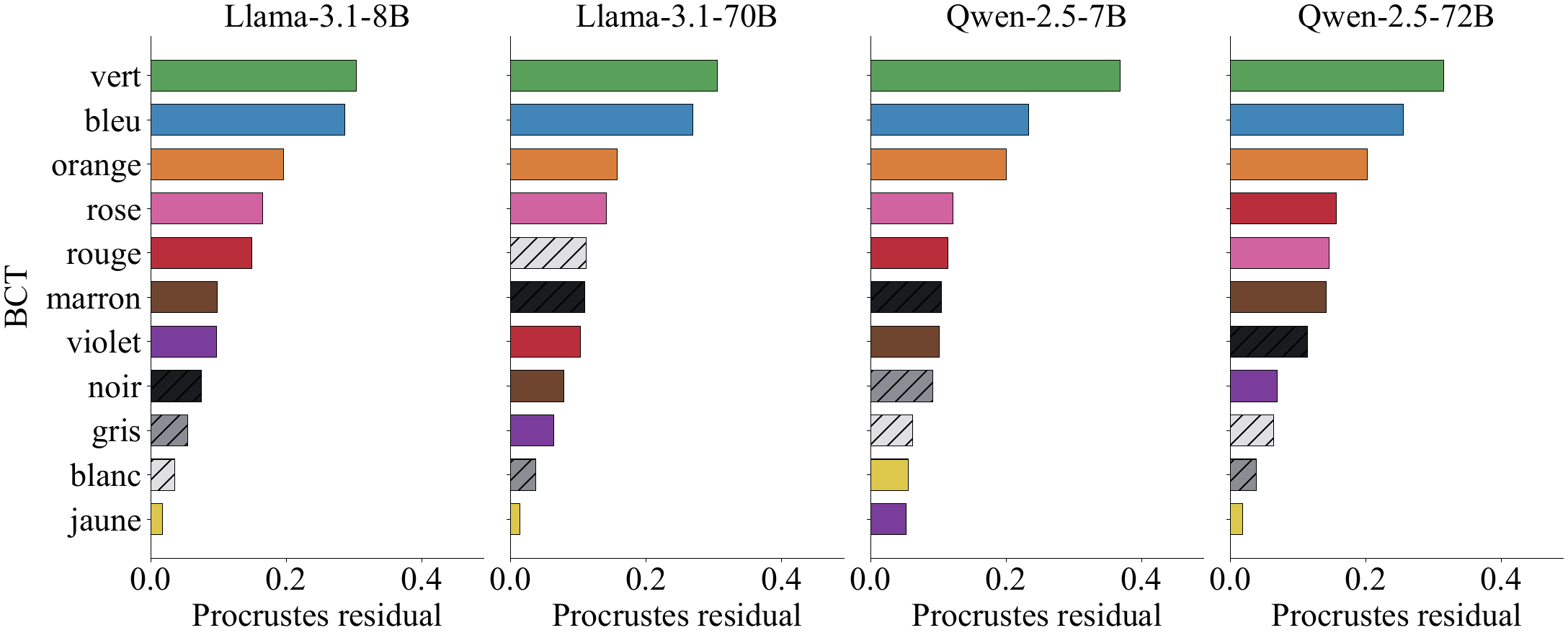}
\caption{BCT}
\label{fig:procrustes_fr_bct}
\end{subfigure}

\medskip

\begin{subfigure}[t]{\textwidth}
\centering
\includegraphics[width=\linewidth]
{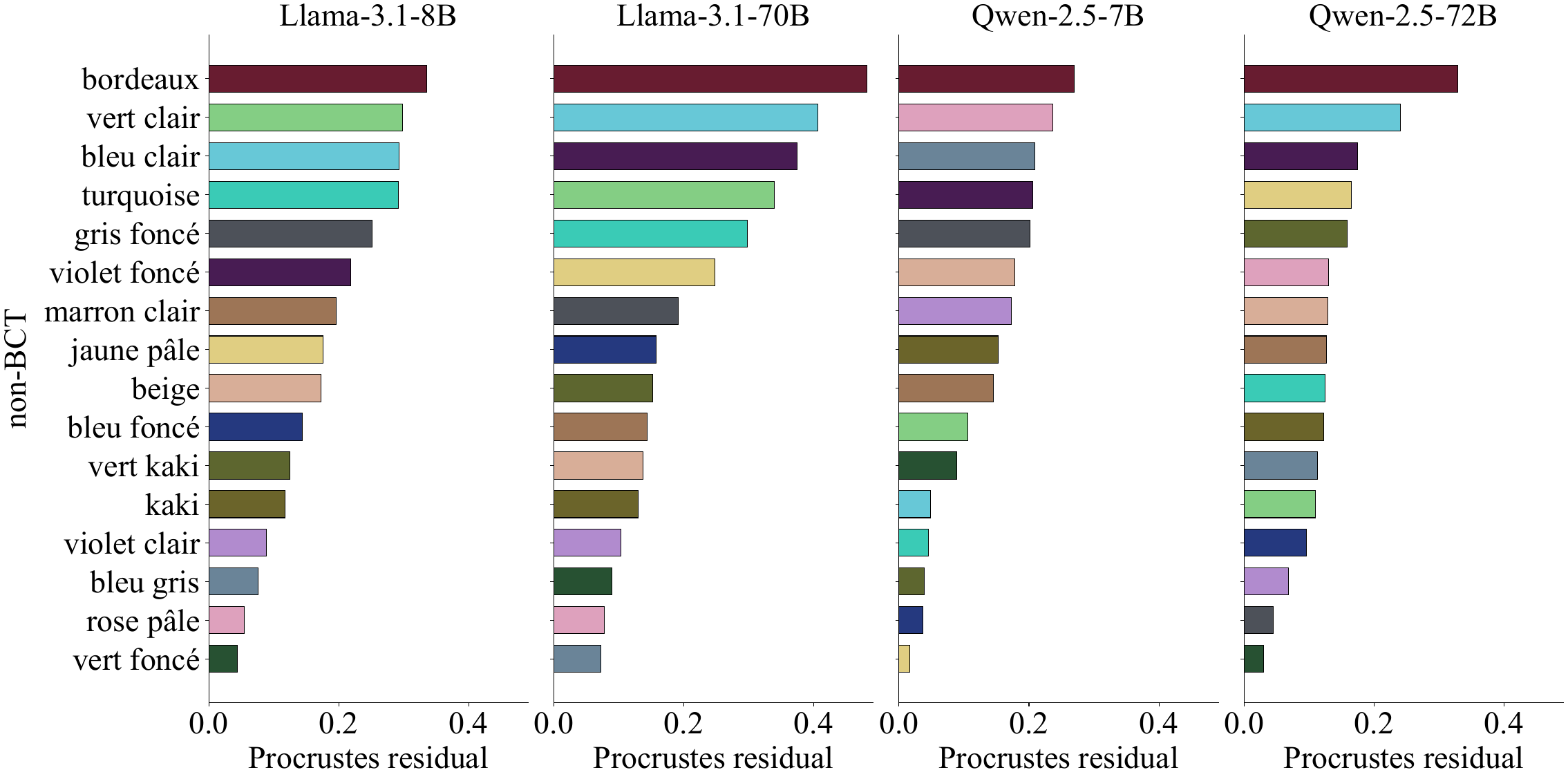}
\caption{Non-BCT}
\label{fig:procrustes_fr_non_bct}
\end{subfigure}

\caption{Per-colour Procrustes residuals
for French centroid representations
across four models. Panels show
(a) basic colour terms and
(b) non-basic colour terms.
Hatched bars mark achromatic terms
projected via the Nystr\"om extension.}
\label{fig:procrustes_fr}
\end{figure*}

We report per-colour Procrustes
residuals for 
lexical-neighbourhood 
centroid representations 
across models and languages.
For each colour term, the residual
is the Euclidean distance between
its recovered MDS coordinate and
its reference CAM16-UCS coordinate
after Procrustes alignment. 
Lower residuals indicate closer local
agreement between recovered MDS and
CAM16-UCS colour geometry. 
Disparity in Table~\ref{tab:mds_all} is the sum
of squared residuals after both configurations are
centred, each scaled to unit norm, and optimally rotated (no further scale factor is fitted).
Each panel is sorted by its own residuals,
largest first; row labels refer to the
Llama-3.1-8B panel, and bar colours identify
terms in the other panels. In BCT panels, hatched
bars indicate achromatic 
colour terms 
projected via the Nystr\"om extension.
Figures~\ref{fig:procrustes_be},
\ref{fig:procrustes_es}, and
\ref{fig:procrustes_fr} report residuals
for British English, Spanish, and
French, respectively, with separate
panels for basic and 
non-basic colour terms.

\subsection{Independent Validation on German Basic Colour Terms}
\label{app:german_validation}

Our hue-reconstruction results use
the
reference geometry from the same dataset
as our lexicons
\citep{mylonas2010online,mylonas2026colour}.
To test generalisation to an independent
reference, we compared English-elicited
model representations against CAM16-UCS
centroids from the raw German BCT data of \citet{saji2025cross}, using their English
glosses.\footnote{We did not evaluate their Japanese 
data because only summary tables are available.}

Hue $\tau$ against this independent ground
truth ($.455$--$.561$) is comparable to,
or slightly higher than, against our own
{\small \textsf{BrEn}} reference
(Table~\ref{tab:mds_all}, $.397$--$.534$),
with BCT circular displacement identical to the {\small \textsf{BrEn}}-reference values
across all four models, indicating our
method generalises beyond the specific
reference matrix used in the main analysis.

We restrict this check to hue and shared
BCTs: their German lexicon also includes terms
distinguished mainly by lightness, such as
\textit{hellblau} (`light blue') and \textit{dunkelgr\"{u}n}
(`dark green') \citep{saji2025cross}.
Disentangling hue from lightness, chroma and
other CAM16 dimensions would
require repeating the full pipeline across
all dimensions, three languages, and four
models; this is beyond the scope of the 
present paper and is left for future work.

\section{Lexical Frequency and Hue
Reconstruction Error}
\label{app:ngram_frequency}

\begin{figure*}[tbp]
\centering
\begin{subfigure}[t]{0.48\textwidth}
\centering
\includegraphics[width=\linewidth]
{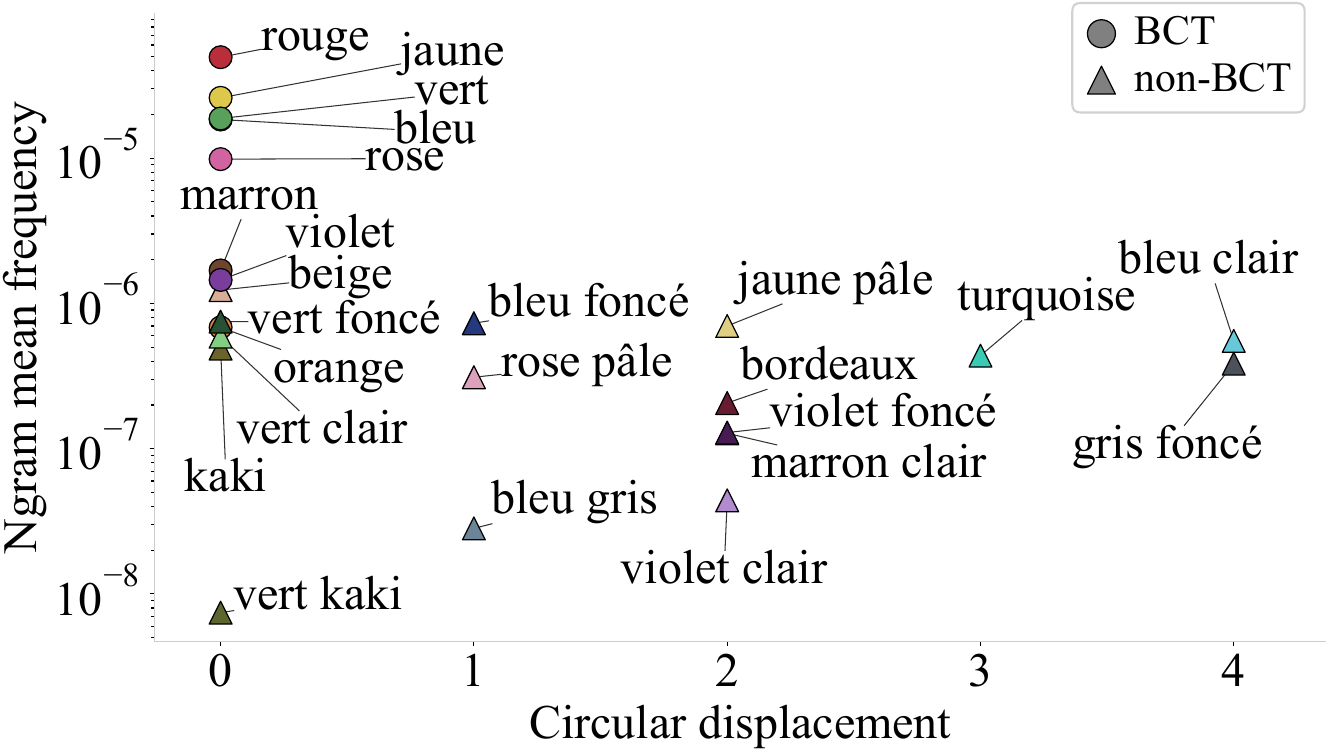}
\caption{French}
\label{fig:ngram_displacement_fr}
\end{subfigure}
\hfill
\begin{subfigure}[t]{0.48\textwidth}
\centering
\includegraphics[width=\linewidth]
{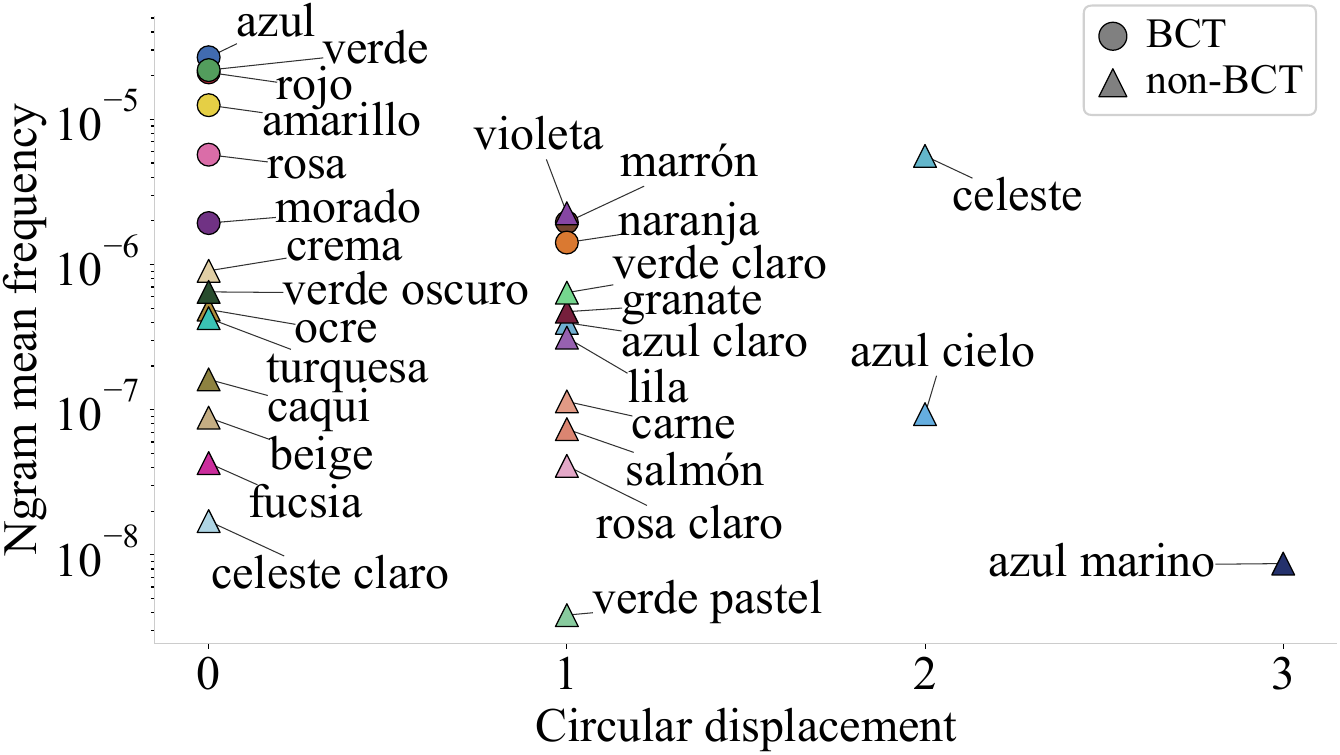}
\caption{Spanish}
\label{fig:ngram_displacement_es}
\end{subfigure}

\caption{Relationship between Google Books Ngram
frequency and circular hue displacement
for French and Spanish colour terms (Llama-3.1-8B).
Axes and markers
follow Figure~\ref{fig:ngram_displacement_en}.
Higher-frequency terms tend to show
smaller hue displacements, with basic
colour terms clustering among the
lowest-error items.}
\label{fig:ngram_displacement_fr_es}
\end{figure*}

Figure~\ref{fig:ngram_displacement_fr_es}
shows the relationship between
Google Books Ngram frequency and
circular hue displacement for
French and Spanish.
Consistent with the British English
analysis in the main text,
higher-frequency colour terms tend to
show lower hue displacement, with
basic colour terms concentrated among
the lowest-error items.

\section{Cross-Linguistic Hue-Sorting Probe Extension}
\label{app:sorting_extension}

The main hue-sorting probe
(\S\ref{sec:sorting_results}) evaluates
{\small \textsf{BrEn}} only; we extend it
to {\small \textsf{Es}} and {\small \textsf{Fr}}
with the same four models, translated
prompts (direct translations of Figure~\ref{fig:sorting_prompt}), and unchanged
methodology.

\begin{figure*}[tbp]
\centering
\begin{subfigure}{0.48\textwidth}
\centering
\includegraphics[width=\linewidth]{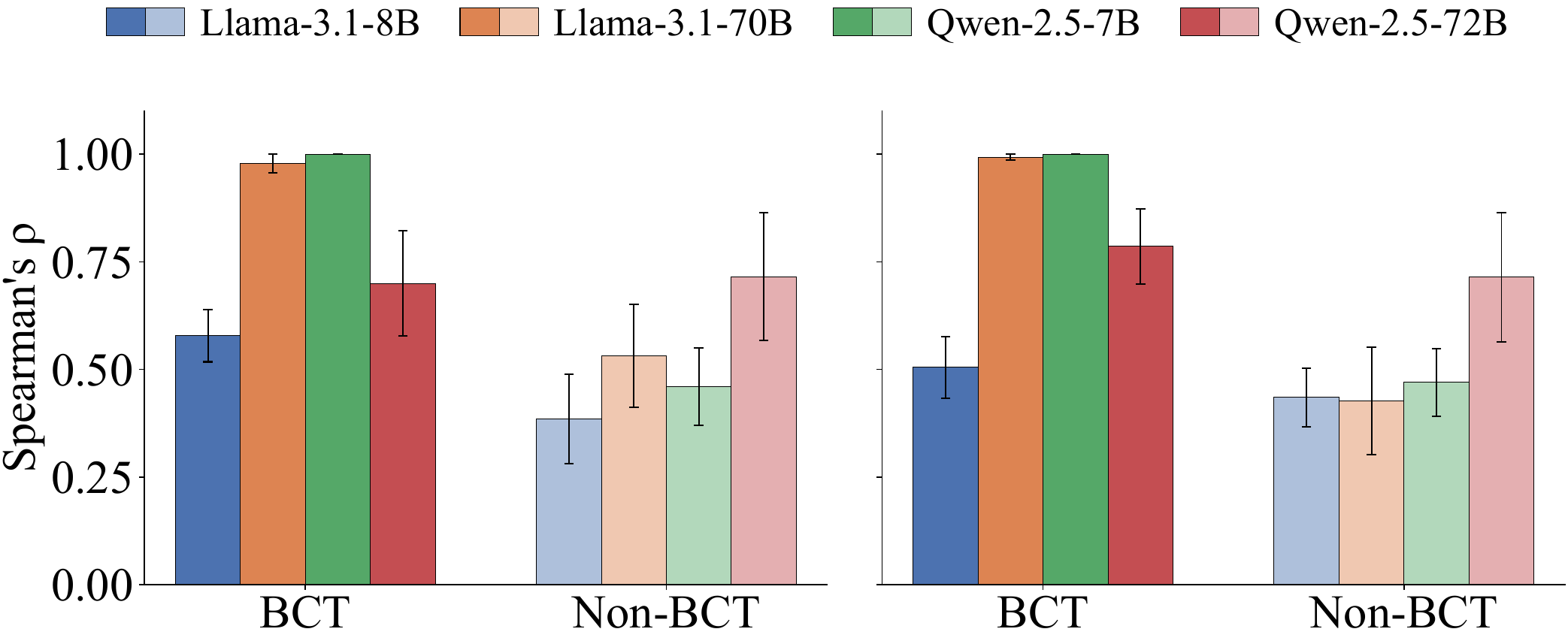}
\caption{{\small \textsf{Es}}}
\label{fig:sorting_es}
\end{subfigure}
\hfill
\begin{subfigure}{0.48\textwidth}
\centering
\includegraphics[width=\linewidth]{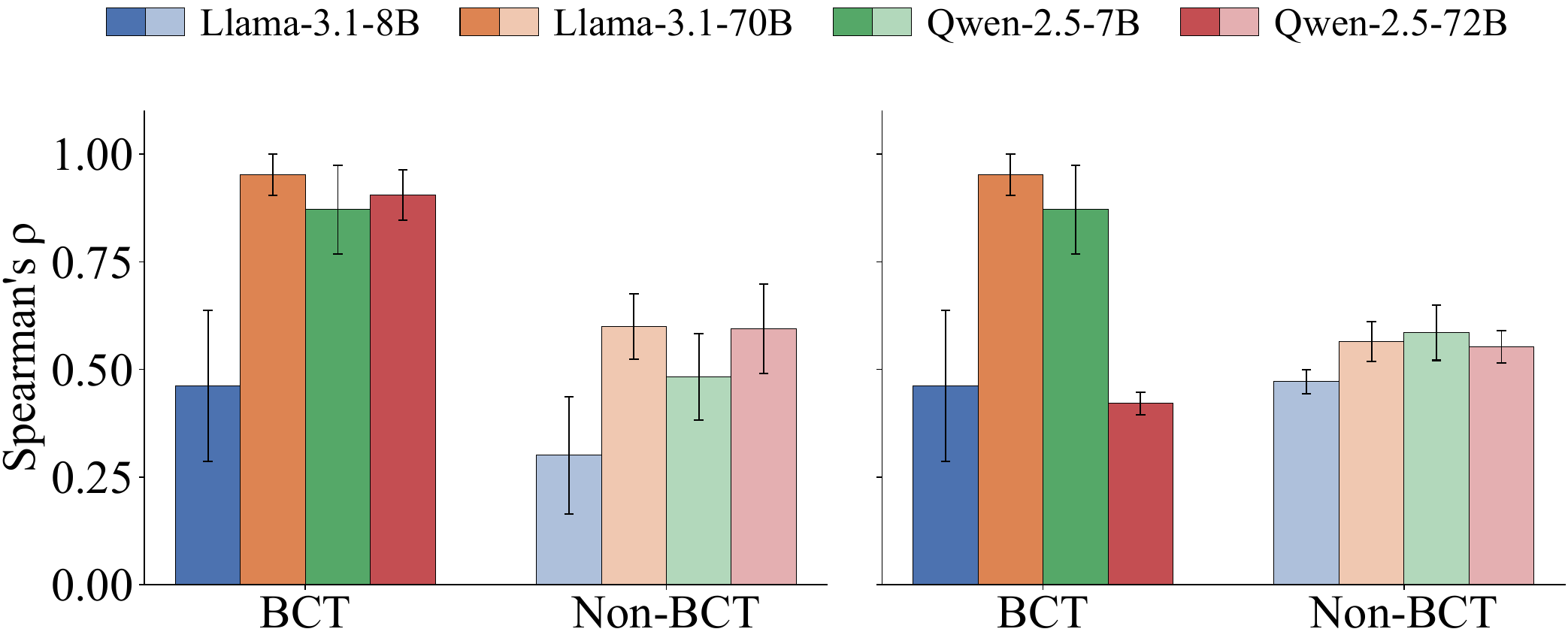}
\caption{{\small \textsf{Fr}}}
\label{fig:sorting_fr}
\end{subfigure}
\caption{Hue sorting on {\small \textsf{Es}}
and {\small \textsf{Fr}}: mean Spearman's
$\rho$ (5 runs) vs.\ CAM16-UCS (left) and
Procrustes-aligned MDS (right). Error
bars: SE.}
\label{fig:sorting_es_fr}
\end{figure*}

BCTs sort more accurately than non-BCTs on average in
each language: mean $\rho$ against reference
hue order ranges $.462$--$1.000$ (BCT) vs.\
$.301$--$.716$ (non-BCT), consistent with
the {\small \textsf{BrEn}} pattern
(Figure~\ref{fig:sorting_be}:
$\rho\!=\!.586$--$.850$ BCT, $.566$--$.748$
non-BCT). Figures~\ref{fig:sorting_es}
and~\ref{fig:sorting_fr} show the full
per-model breakdown for
{\small \textsf{Es}} and {\small \textsf{Fr}},
in the same format as
Figure~\ref{fig:sorting_be}.

The dissociation also extends to French:
as in {\small \textsf{BrEn}}, where
Qwen-2.5-72B's BCT sorting aligns more
strongly with CAM16-UCS than its own MDS
geometry ($\rho_{\mathrm{ref}}\!=\!.586$ vs.\
$\rho_{\mathrm{MDS}}\!=\!.381$), the same
holds in {\small \textsf{Fr}}
($\rho_{\mathrm{ref}}\!=\!.905$ vs.\
$\rho_{\mathrm{MDS}}\!=\!.421$), further
supporting that sorting and hidden-state
geometry are complementary, not redundant.

\FloatBarrier

\begin{table*}[p]
\scriptsize
\setlength{\tabcolsep}{3pt}

\begin{minipage}[t]{0.32\textwidth}
\begin{tabular}{@{}>{\raggedright\arraybackslash}p{2.3cm}cccc@{}}
  \toprule
  \textbf{Colour name} & \llamaSmall & \llamaBig & \qwenSmall & \qwenBig \\
  \midrule
  \texttt{acid\_\allowbreak{}green} &  &  &  & \checkmark \\
  \texttt{alabaster} & \checkmark & \checkmark &  & \checkmark \\
  \texttt{albino} & \checkmark &  &  &  \\
  \texttt{amber} & \checkmark & \checkmark & \checkmark & \checkmark \\
  \texttt{amethyst} &  &  &  & \checkmark \\
  \texttt{apple\_\allowbreak{}green} &  &  & \checkmark & \checkmark \\
  \texttt{apricot} & \checkmark & \checkmark & \checkmark & \checkmark \\
\bottomrule
  \end{tabular}
\end{minipage}%
\hfill
\begin{minipage}[t]{0.32\textwidth}
  \begin{tabular}{@{}>{\raggedright\arraybackslash}p{2.3cm}cccc@{}}
  \toprule
  \textbf{Colour name} & \llamaSmall & \llamaBig & \qwenSmall & \qwenBig \\
  \midrule
  \texttt{chartreuse} & \checkmark & \checkmark & \checkmark & \checkmark \\
  \texttt{chartreuse\_\allowbreak{}green} & \checkmark &  &  &  \\
  \texttt{cherry} &  &  & \checkmark &  \\
  \texttt{cherry\_\allowbreak{}red} &  &  & \checkmark &  \\
  \texttt{chestnut} & \checkmark & \checkmark & \checkmark & \checkmark \\
  \texttt{chocolate} & \checkmark &  &  & \checkmark \\
  \texttt{chrome} & \checkmark &  &  &  \\
\bottomrule
  \end{tabular}
\end{minipage}%
\hfill
\begin{minipage}[t]{0.32\textwidth}
  \begin{tabular}{@{}>{\raggedright\arraybackslash}p{2.3cm}cccc@{}}
  \toprule
  \textbf{Colour name} & \llamaSmall & \llamaBig & \qwenSmall & \qwenBig \\
  \midrule
  \texttt{forest\_\allowbreak{}green} & \checkmark & \checkmark & \checkmark & \checkmark \\
  \texttt{frost} &  & \checkmark &  &  \\
  \texttt{fuchsia} & \checkmark & \checkmark & \checkmark & \checkmark \\
  \texttt{garnet} & \checkmark & \checkmark &  &  \\
  \texttt{gold} & \checkmark & \checkmark &  & \checkmark \\
  \texttt{golden} & \checkmark & \checkmark & \checkmark &  \\
  \texttt{golden\_\allowbreak{}brown} & \checkmark & \checkmark & \checkmark &  \\
\bottomrule
  \end{tabular}
\end{minipage}

\caption{All unique normalised outputs extracted as candidate colour names from each model for British English. A \checkmark indicates
that a model produced the name:
Llama-3.1-8B (\llamaSmall),
Llama-3.1-70B (\llamaBig),
Qwen-2.5-7B (\qwenSmall), and
Qwen-2.5-72B (\qwenBig). (Part 1/2)}
\label{tab:appendix_synonyms_be_1}
\end{table*}

\begin{table*}[p]
\scriptsize
\setlength{\tabcolsep}{3pt}

\begin{minipage}[t]{0.32\textwidth}
  \begin{tabular}{@{}>{\raggedright\arraybackslash}p{2.3cm}cccc@{}}
  \toprule
  \textbf{Colour name} & \llamaSmall & \llamaBig & \qwenSmall & \qwenBig \\
  \midrule
  \texttt{light\_\allowbreak{}green} & \checkmark &  & \checkmark & \checkmark \\
  \texttt{light\_\allowbreak{}pink} &  &  & \checkmark &  \\
  \texttt{lilac} & \checkmark & \checkmark & \checkmark & \checkmark \\
  \texttt{lilac\_\allowbreak{}pink} & \checkmark &  &  &  \\
  \texttt{lilacine} & \checkmark &  &  &  \\
  \texttt{lime} & \checkmark & \checkmark & \checkmark & \checkmark \\
  \texttt{lime\_\allowbreak{}green} & \checkmark &  & \checkmark &  \\
\bottomrule
  \end{tabular}
\end{minipage}%
\hfill
\begin{minipage}[t]{0.32\textwidth}
  \begin{tabular}{@{}>{\raggedright\arraybackslash}p{2.3cm}cccc@{}}
  \toprule
  \textbf{Colour name} & \llamaSmall & \llamaBig & \qwenSmall & \qwenBig \\
  \midrule
  \texttt{peach} & \checkmark & \checkmark & \checkmark & \checkmark \\
  \texttt{peach\_\allowbreak{}pink} &  &  & \checkmark &  \\
  \texttt{pearl} &  & \checkmark &  & \checkmark \\
  \texttt{persimmon} &  & \checkmark &  &  \\
  \texttt{pewter} & \checkmark & \checkmark &  &  \\
  \texttt{pine\_\allowbreak{}green} &  &  &  & \checkmark \\
  \texttt{pink} & \checkmark & \checkmark & \checkmark &  \\
\bottomrule
  \end{tabular}
\end{minipage}%
\hfill
\begin{minipage}[t]{0.32\textwidth}
  \begin{tabular}{@{}>{\raggedright\arraybackslash}p{2.3cm}cccc@{}}
  \toprule
  \textbf{Colour name} & \llamaSmall & \llamaBig & \qwenSmall & \qwenBig \\
  \midrule
  \texttt{sandy\_\allowbreak{}brown} &  &  &  & \checkmark \\
  \texttt{sapphire} & \checkmark & \checkmark &  & \checkmark \\
  \texttt{scarlet} & \checkmark & \checkmark & \checkmark & \checkmark \\
  \texttt{sea\_\allowbreak{}green} &  &  & \checkmark & \checkmark \\
  \texttt{seafoam} & \checkmark & \checkmark &  & \checkmark \\
  \texttt{seafoam\_\allowbreak{}green} &  &  &  & \checkmark \\
  \texttt{sepia} & \checkmark & \checkmark &  &  \\
\bottomrule
  \end{tabular}
\end{minipage}

\caption{All unique normalised outputs extracted as candidate colour names from each model for British English. 
A \checkmark indicates
that a model produced the name:
Llama-3.1-8B (\llamaSmall),
Llama-3.1-70B (\llamaBig),
Qwen-2.5-7B (\qwenSmall), and
Qwen-2.5-72B (\qwenBig). (Part 2/2)}
\label{tab:appendix_synonyms_be_2}
\end{table*}

\begin{table*}[p]
\scriptsize
\setlength{\tabcolsep}{3pt}

\begin{minipage}[t]{0.32\textwidth}
  \begin{tabular}{@{}>{\raggedright\arraybackslash}p{2.3cm}cccc@{}}
  \toprule
  \textbf{Colour name} & \llamaSmall & \llamaBig & \qwenSmall & \qwenBig \\
  \midrule
  \texttt{\_\allowbreak{}a\_\allowbreak{}n\_\allowbreak{}carmin\_\allowbreak{}claro} &  &  & \checkmark &  \\
  \texttt{\_\allowbreak{}e\_\allowbreak{}bebe} &  &  & \checkmark &  \\
  \texttt{\_\allowbreak{}i\_\allowbreak{}p\_\allowbreak{}pastel} &  &  & \checkmark &  \\
  \texttt{\_\allowbreak{}o\_\allowbreak{}salmon} &  &  & \checkmark &  \\
  \texttt{abrasador} &  &  & \checkmark &  \\
  \texttt{aceituna} &  &  & \checkmark &  \\
  \texttt{acero} & \checkmark &  & \checkmark & \checkmark \\
\bottomrule
  \end{tabular}
\end{minipage}%
\hfill
\begin{minipage}[t]{0.32\textwidth}
  \begin{tabular}{@{}>{\raggedright\arraybackslash}p{2.3cm}cccc@{}}
  \toprule
  \textbf{Colour name} & \llamaSmall & \llamaBig & \qwenSmall & \qwenBig \\
  \midrule
  \texttt{ambar} &  & \checkmark & \checkmark & \checkmark \\
  \texttt{ambarante} &  &  & \checkmark &  \\
  \texttt{anaranjado} & \checkmark & \checkmark & \checkmark & \checkmark \\
  \texttt{anaranjado\_\allowbreak{}claro} & \checkmark &  &  &  \\
  \texttt{anaranjado\_\allowbreak{}oscuro} & \checkmark &  &  &  \\
  \texttt{anaranjado\_\allowbreak{}palido} & \checkmark &  &  &  \\
  \texttt{anaranjado\_\allowbreak{}rosa} &  &  & \checkmark &  \\
\bottomrule
  \end{tabular}
\end{minipage}%
\hfill
\begin{minipage}[t]{0.32\textwidth}
  \begin{tabular}{@{}>{\raggedright\arraybackslash}p{2.3cm}cccc@{}}
  \toprule
  \textbf{Colour name} & \llamaSmall & \llamaBig & \qwenSmall & \qwenBig \\
  \midrule
  \texttt{azul\_\allowbreak{}marino} & \checkmark &  & \checkmark &  \\
  \texttt{azul\_\allowbreak{}marino\_\allowbreak{}claro} &  &  &  & \checkmark \\
  \texttt{azul\_\allowbreak{}maritimo} &  &  & \checkmark &  \\
  \texttt{azul\_\allowbreak{}navy} &  & \checkmark &  &  \\
  \texttt{azul\_\allowbreak{}negro} & \checkmark &  & \checkmark &  \\
  \texttt{azul\_\allowbreak{}noche} &  &  &  & \checkmark \\
  \texttt{azul\_\allowbreak{}notte} &  & \checkmark &  &  \\
\bottomrule
  \end{tabular}
\end{minipage}

\caption{All unique normalised outputs extracted as candidate colour names from each model for Spanish. A \checkmark indicates
that a model produced the name:
Llama-3.1-8B (\llamaSmall),
Llama-3.1-70B (\llamaBig),
Qwen-2.5-7B (\qwenSmall), and
Qwen-2.5-72B (\qwenBig). (Part 1/5)}
\label{tab:appendix_synonyms_es_1}
\end{table*}

\begin{table*}[p]
\scriptsize
\setlength{\tabcolsep}{3pt}

\begin{minipage}[t]{0.32\textwidth}
  \begin{tabular}{@{}>{\raggedright\arraybackslash}p{2.3cm}cccc@{}}
  \toprule
  \textbf{Colour name} & \llamaSmall & \llamaBig & \qwenSmall & \qwenBig \\
  \midrule
  \texttt{blanco\_\allowbreak{}de\_\allowbreak{}plata} & \checkmark &  &  &  \\
  \texttt{blanco\_\allowbreak{}niveo} &  &  &  & \checkmark \\
  \texttt{blanco\_\allowbreak{}opaco} & \checkmark &  &  &  \\
  \texttt{blanco\_\allowbreak{}oscuro} &  &  & \checkmark &  \\
  \texttt{blanco\_\allowbreak{}sucio} &  & \checkmark &  &  \\
  \texttt{blanquecino} & \checkmark &  &  &  \\
  \texttt{blush} &  & \checkmark &  &  \\
\bottomrule
  \end{tabular}
\end{minipage}%
\hfill
\begin{minipage}[t]{0.32\textwidth}
  \begin{tabular}{@{}>{\raggedright\arraybackslash}p{2.3cm}cccc@{}}
  \toprule
  \textbf{Colour name} & \llamaSmall & \llamaBig & \qwenSmall & \qwenBig \\
  \midrule
  \texttt{ceniza} &  & \checkmark & \checkmark & \checkmark \\
  \texttt{cenizo} &  & \checkmark &  &  \\
  \texttt{cereza} &  & \checkmark & \checkmark & \checkmark \\
  \texttt{cereza\_\allowbreak{}bright} &  &  &  & \checkmark \\
  \texttt{cerise} &  &  & \checkmark &  \\
  \texttt{ceruleo} & \checkmark & \checkmark &  &  \\
  \texttt{chamois} &  &  &  & \checkmark \\
\bottomrule
  \end{tabular}
\end{minipage}%
\hfill
\begin{minipage}[t]{0.32\textwidth}
  \begin{tabular}{@{}>{\raggedright\arraybackslash}p{2.3cm}cccc@{}}
  \toprule
  \textbf{Colour name} & \llamaSmall & \llamaBig & \qwenSmall & \qwenBig \\
  \midrule
  \texttt{escarlata} & \checkmark & \checkmark & \checkmark & \checkmark \\
  \texttt{escuro} &  &  & \checkmark &  \\
  \texttt{esmalte} & \checkmark &  &  &  \\
  \texttt{esmeralda} & \checkmark & \checkmark & \checkmark & \checkmark \\
  \texttt{esmeralda\_\allowbreak{}claro} &  & \checkmark & \checkmark &  \\
  \texttt{esmeralda\_\allowbreak{}leve} &  &  & \checkmark &  \\
  \texttt{esmeralda\_\allowbreak{}suave} &  &  & \checkmark &  \\
\bottomrule
  \end{tabular}
\end{minipage}

\caption{All unique normalised outputs extracted as candidate colour names from each model for Spanish. A \checkmark indicates
that a model produced the name:
Llama-3.1-8B (\llamaSmall),
Llama-3.1-70B (\llamaBig),
Qwen-2.5-7B (\qwenSmall), and
Qwen-2.5-72B (\qwenBig). (Part 2/5)}
\label{tab:appendix_synonyms_es_2}
\end{table*}

\begin{table*}[p]
\scriptsize
\setlength{\tabcolsep}{3pt}

\begin{minipage}[t]{0.32\textwidth}
  \begin{tabular}{@{}>{\raggedright\arraybackslash}p{2.3cm}cccc@{}}
  \toprule
  \textbf{Colour name} & \llamaSmall & \llamaBig & \qwenSmall & \qwenBig \\
  \midrule
  \texttt{hoja\_\allowbreak{}clara} &  &  & \checkmark &  \\
  \texttt{hoja\_\allowbreak{}claro} &  &  & \checkmark &  \\
  \texttt{hoja\_\allowbreak{}madura} &  &  & \checkmark &  \\
  \texttt{hoja\_\allowbreak{}muda} &  &  & \checkmark &  \\
  \texttt{hoja\_\allowbreak{}seca} &  &  & \checkmark &  \\
  \texttt{hot\_\allowbreak{}pink} &  &  & \checkmark &  \\
  \texttt{hueso} &  &  &  & \checkmark \\
\bottomrule
  \end{tabular}
\end{minipage}%
\hfill
\begin{minipage}[t]{0.32\textwidth}
  \begin{tabular}{@{}>{\raggedright\arraybackslash}p{2.3cm}cccc@{}}
  \toprule
  \textbf{Colour name} & \llamaSmall & \llamaBig & \qwenSmall & \qwenBig \\
  \midrule
  \texttt{maltes} &  &  & \checkmark &  \\
  \texttt{malva} & \checkmark & \checkmark &  & \checkmark \\
  \texttt{mandarina} &  & \checkmark &  & \checkmark \\
  \texttt{manteca} &  & \checkmark &  &  \\
  \texttt{mantequilla} & \checkmark &  &  &  \\
  \texttt{manto} & \checkmark &  &  &  \\
  \texttt{manzana} & \checkmark &  &  & \checkmark \\
\bottomrule
  \end{tabular}
\end{minipage}%
\hfill
\begin{minipage}[t]{0.32\textwidth}
  \begin{tabular}{@{}>{\raggedright\arraybackslash}p{2.3cm}cccc@{}}
  \toprule
  \textbf{Colour name} & \llamaSmall & \llamaBig & \qwenSmall & \qwenBig \\
  \midrule
  \texttt{narancia\_\allowbreak{}rosado} &  &  & \checkmark &  \\
  \texttt{narancilla} &  &  & \checkmark &  \\
  \texttt{narancja\_\allowbreak{}oscuro} &  &  & \checkmark &  \\
  \texttt{narando\_\allowbreak{}oscuro} &  &  & \checkmark &  \\
  \texttt{naranio\_\allowbreak{}anceto} &  &  & \checkmark &  \\
  \texttt{naranja} & \checkmark &  &  &  \\
  \texttt{naranja\_\allowbreak{}bahama} &  &  & \checkmark &  \\
\bottomrule
  \end{tabular}
\end{minipage}

\caption{All unique normalised outputs extracted as candidate colour names from each model for Spanish. A \checkmark indicates
that a model produced the name:
Llama-3.1-8B (\llamaSmall),
Llama-3.1-70B (\llamaBig),
Qwen-2.5-7B (\qwenSmall), and
Qwen-2.5-72B (\qwenBig). (Part 3/5)}
\label{tab:appendix_synonyms_es_3}
\end{table*}

\begin{table*}[p]
\scriptsize
\setlength{\tabcolsep}{3pt}

\begin{minipage}[t]{0.32\textwidth}
  \begin{tabular}{@{}>{\raggedright\arraybackslash}p{2.3cm}cccc@{}}
  \toprule
  \textbf{Colour name} & \llamaSmall & \llamaBig & \qwenSmall & \qwenBig \\
  \midrule
  \texttt{nevado} &  &  & \checkmark &  \\
  \texttt{nieve} & \checkmark & \checkmark &  &  \\
  \texttt{niveo} &  & \checkmark &  & \checkmark \\
  \texttt{nlaranja} &  &  & \checkmark &  \\
  \texttt{noche} &  &  & \checkmark &  \\
  \texttt{nrojo} &  &  & \checkmark &  \\
  \texttt{nude} &  &  &  & \checkmark \\
\bottomrule
  \end{tabular}
\end{minipage}%
\hfill
\begin{minipage}[t]{0.32\textwidth}
  \begin{tabular}{@{}>{\raggedright\arraybackslash}p{2.3cm}cccc@{}}
  \toprule
  \textbf{Colour name} & \llamaSmall & \llamaBig & \qwenSmall & \qwenBig \\
  \midrule
  \texttt{pescado} &  & \checkmark &  &  \\
  \texttt{piloso} &  &  & \checkmark &  \\
  \texttt{pimiento} &  &  & \checkmark &  \\
  \texttt{pink} &  &  & \checkmark &  \\
  \texttt{pino} &  & \checkmark &  &  \\
  \texttt{pistache} &  &  & \checkmark &  \\
  \texttt{pistachio} &  &  & \checkmark &  \\
\bottomrule
  \end{tabular}
\end{minipage}%
\hfill
\begin{minipage}[t]{0.32\textwidth}
  \begin{tabular}{@{}>{\raggedright\arraybackslash}p{2.3cm}cccc@{}}
  \toprule
  \textbf{Colour name} & \llamaSmall & \llamaBig & \qwenSmall & \qwenBig \\
  \midrule
  \texttt{rosa\_\allowbreak{}carmesi} &  &  & \checkmark &  \\
  \texttt{rosa\_\allowbreak{}claro} & \checkmark &  &  &  \\
  \texttt{rosa\_\allowbreak{}fuerte} &  &  & \checkmark & \checkmark \\
  \texttt{rosa\_\allowbreak{}intenso} &  & \checkmark & \checkmark &  \\
  \texttt{rosa\_\allowbreak{}leve} &  &  & \checkmark &  \\
  \texttt{rosa\_\allowbreak{}manzana} &  &  & \checkmark &  \\
  \texttt{rosa\_\allowbreak{}neon} &  & \checkmark &  &  \\
\bottomrule
  \end{tabular}
\end{minipage}

\caption{All unique normalised outputs extracted as candidate colour names from each model for Spanish. A \checkmark indicates
that a model produced the name:
Llama-3.1-8B (\llamaSmall),
Llama-3.1-70B (\llamaBig),
Qwen-2.5-7B (\qwenSmall), and
Qwen-2.5-72B (\qwenBig). (Part 4/5)}
\label{tab:appendix_synonyms_es_4}
\end{table*}

\begin{table*}[p]
\scriptsize
\setlength{\tabcolsep}{3pt}

\begin{minipage}[t]{0.32\textwidth}
  \begin{tabular}{@{}>{\raggedright\arraybackslash}p{2.3cm}cccc@{}}
  \toprule
  \textbf{Colour name} & \llamaSmall & \llamaBig & \qwenSmall & \qwenBig \\
  \midrule
  \texttt{tangerina} &  & \checkmark & \checkmark &  \\
  \texttt{teal} &  &  &  & \checkmark \\
  \texttt{tenebroso} &  &  &  & \checkmark \\
  \texttt{tenue} &  & \checkmark &  &  \\
  \texttt{terciopelo} & \checkmark &  &  &  \\
  \texttt{terra\_\allowbreak{}cotta} &  &  & \checkmark &  \\
  \texttt{terracota} & \checkmark & \checkmark & \checkmark & \checkmark \\
\bottomrule
  \end{tabular}
\end{minipage}%
\hfill
\begin{minipage}[t]{0.32\textwidth}
  \begin{tabular}{@{}>{\raggedright\arraybackslash}p{2.3cm}cccc@{}}
  \toprule
  \textbf{Colour name} & \llamaSmall & \llamaBig & \qwenSmall & \qwenBig \\
  \midrule
  \texttt{vainilla} &  & \checkmark & \checkmark &  \\
  \texttt{vampiro} &  &  & \checkmark &  \\
  \texttt{vapor} &  &  & \checkmark &  \\
  \texttt{vaporoso} &  &  & \checkmark &  \\
  \texttt{vellon} &  &  & \checkmark &  \\
  \texttt{verde} & \checkmark &  &  &  \\
  \texttt{verde\_\allowbreak{}aceituna} & \checkmark &  &  &  \\
\bottomrule
  \end{tabular}
\end{minipage}%
\hfill
\begin{minipage}[t]{0.32\textwidth}
  \begin{tabular}{@{}>{\raggedright\arraybackslash}p{2.3cm}cccc@{}}
  \toprule
  \textbf{Colour name} & \llamaSmall & \llamaBig & \qwenSmall & \qwenBig \\
  \midrule
  \texttt{verde\_\allowbreak{}mezcla} & \checkmark &  &  &  \\
  \texttt{verde\_\allowbreak{}miel} & \checkmark &  &  &  \\
  \texttt{verde\_\allowbreak{}militar} &  &  &  & \checkmark \\
  \texttt{verde\_\allowbreak{}mint} & \checkmark & \checkmark &  & \checkmark \\
  \texttt{verde\_\allowbreak{}mohel} & \checkmark &  &  &  \\
  \texttt{verde\_\allowbreak{}moscas} & \checkmark &  &  &  \\
  \texttt{verde\_\allowbreak{}musgo} & \checkmark & \checkmark &  & \checkmark \\
\bottomrule
  \end{tabular}
\end{minipage}

\caption{All unique normalised outputs extracted as candidate colour names from each model for Spanish. A \checkmark indicates
that a model produced the name:
Llama-3.1-8B (\llamaSmall),
Llama-3.1-70B (\llamaBig),
Qwen-2.5-7B (\qwenSmall), and
Qwen-2.5-72B (\qwenBig). (Part 5/5)}
\label{tab:appendix_synonyms_es_5}
\end{table*}

\begin{table*}[p]
\scriptsize
\setlength{\tabcolsep}{3pt}

\begin{minipage}[t]{0.32\textwidth}
  \begin{tabular}{@{}>{\raggedright\arraybackslash}p{2.3cm}cccc@{}}
  \toprule
  \textbf{Colour name} & \llamaSmall & \llamaBig & \qwenSmall & \qwenBig \\
  \midrule
  \texttt{abricot} &  & \checkmark &  &  \\
  \texttt{acajou} & \checkmark &  &  &  \\
  \texttt{achromatic} &  &  & \checkmark &  \\
  \texttt{acier} &  &  &  & \checkmark \\
  \texttt{alabaster} &  &  &  & \checkmark \\
  \texttt{alabastre} &  &  &  & \checkmark \\
  \texttt{albatre} & \checkmark &  &  & \checkmark \\
  \texttt{albe} &  & \checkmark & \checkmark &  \\
  \texttt{albeole} &  &  & \checkmark &  \\
  \texttt{albus} & \checkmark &  &  &  \\
  \texttt{amarante} &  &  & \checkmark &  \\
  \texttt{amaranthe} &  &  & \checkmark &  \\
  \texttt{ambre} &  & \checkmark & \checkmark & \checkmark \\
  \texttt{amethyste} &  & \checkmark & \checkmark &  \\
  \texttt{anthracite} & \checkmark & \checkmark & \checkmark & \checkmark \\
  \texttt{aqua} & \checkmark &  &  & \checkmark \\
  \texttt{aquamarine} &  &  & \checkmark &  \\
  \texttt{ardoise} &  & \checkmark &  & \checkmark \\
  \texttt{argent} &  & \checkmark &  &  \\
  \texttt{argente} &  &  &  & \checkmark \\
  \texttt{argente\_\allowbreak{}clair} &  &  &  & \checkmark \\
  \texttt{argentin} &  &  &  & \checkmark \\
  \texttt{ash} &  &  & \checkmark &  \\
  \texttt{ash\_\allowbreak{}grey} &  &  & \checkmark &  \\
  \texttt{ashan} &  &  & \checkmark &  \\
  \texttt{ashpit} &  &  & \checkmark &  \\
  \texttt{ashpitaled} &  &  & \checkmark &  \\
  \texttt{aubergine} &  & \checkmark &  &  \\
  \texttt{azur} & \checkmark & \checkmark & \checkmark & \checkmark \\
  \texttt{azur\_\allowbreak{}clair} &  & \checkmark &  &  \\
  \texttt{azur\_\allowbreak{}fonce} &  & \checkmark &  & \checkmark \\
  \texttt{azure} &  &  & \checkmark &  \\
  \texttt{bahut} &  &  & \checkmark &  \\
  \bottomrule
  \end{tabular}
\end{minipage}%
\hfill
\begin{minipage}[t]{0.32\textwidth}
  \begin{tabular}{@{}>{\raggedright\arraybackslash}p{2.3cm}cccc@{}}
  \toprule
  \textbf{Colour name} & \llamaSmall & \llamaBig & \qwenSmall & \qwenBig \\
  \midrule
  \texttt{beige} & \checkmark & \checkmark & \checkmark & \checkmark \\
  \texttt{beige\_\allowbreak{}clair} &  & \checkmark &  &  \\
  \texttt{beige\_\allowbreak{}fonce} &  & \checkmark &  & \checkmark \\
  \texttt{berrelle} &  &  & \checkmark &  \\
  \texttt{beurre} & \checkmark & \checkmark &  &  \\
  \texttt{black} &  &  & \checkmark &  \\
  \texttt{blanc\_\allowbreak{}casein} & \checkmark &  &  &  \\
\bottomrule
  \end{tabular}
\end{minipage}%
\hfill
\begin{minipage}[t]{0.32\textwidth}
  \begin{tabular}{@{}>{\raggedright\arraybackslash}p{2.3cm}cccc@{}}
  \toprule
  \textbf{Colour name} & \llamaSmall & \llamaBig & \qwenSmall & \qwenBig \\
  \midrule
  \texttt{bleu\_\allowbreak{}marine} &  & \checkmark &  &  \\
  \texttt{bleu\_\allowbreak{}metallique} & \checkmark &  &  &  \\
  \texttt{bleu\_\allowbreak{}noir} &  &  & \checkmark &  \\
  \texttt{bleu\_\allowbreak{}nuit} & \checkmark & \checkmark &  & \checkmark \\
  \texttt{bleu\_\allowbreak{}pale} & \checkmark & \checkmark & \checkmark & \checkmark \\
  \texttt{bleu\_\allowbreak{}pastel} & \checkmark &  &  &  \\
  \texttt{bleu\_\allowbreak{}pourpre} & \checkmark &  &  &  \\
\bottomrule
  \end{tabular}
\end{minipage}

\caption{All unique normalised outputs extracted as candidate colour names from each model for French. A \checkmark indicates
that a model produced the name:
Llama-3.1-8B (\llamaSmall),
Llama-3.1-70B (\llamaBig),
Qwen-2.5-7B (\qwenSmall), and
Qwen-2.5-72B (\qwenBig). (Part 1/5)}
\label{tab:appendix_synonyms_fr_1}
\end{table*}

\begin{table*}[p]
\scriptsize
\setlength{\tabcolsep}{3pt}

\begin{minipage}[t]{0.32\textwidth}
  \begin{tabular}{@{}>{\raggedright\arraybackslash}p{2.3cm}cccc@{}}
  \toprule
  \textbf{Colour name} & \llamaSmall & \llamaBig & \qwenSmall & \qwenBig \\
  \midrule
  \texttt{bruni} &  &  & \checkmark &  \\
  \texttt{cacao} & \checkmark &  &  &  \\
  \texttt{cacaos} & \checkmark &  &  &  \\
  \texttt{cafe} &  & \checkmark &  & \checkmark \\
  \texttt{camel} &  & \checkmark &  &  \\
  \texttt{canari} & \checkmark &  & \checkmark &  \\
  \texttt{cannelle} & \checkmark & \checkmark &  &  \\
  \texttt{caramel} & \checkmark &  & \checkmark & \checkmark \\
  \texttt{carmin} & \checkmark & \checkmark & \checkmark & \checkmark \\
  \texttt{carmin\_\allowbreak{}pale} &  & \checkmark &  &  \\
  \texttt{carmine} &  &  & \checkmark &  \\
  \texttt{carotte} & \checkmark & \checkmark & \checkmark & \checkmark \\
  \texttt{celadon} & \checkmark &  &  &  \\
  \texttt{celeal} &  &  & \checkmark &  \\
  \texttt{celeste} & \checkmark & \checkmark &  &  \\
  \texttt{cendre} & \checkmark & \checkmark &  &  \\
  \texttt{cerise} &  &  & \checkmark & \checkmark \\
  \texttt{cerulean} & \checkmark &  &  &  \\
  \texttt{ceruleen} & \checkmark &  &  &  \\
  \texttt{chair} &  &  &  & \checkmark \\
  \texttt{chamois} & \checkmark & \checkmark &  & \checkmark \\
  \texttt{charbon} & \checkmark & \checkmark & \checkmark & \checkmark \\
  \texttt{charbonne} &  &  & \checkmark &  \\
  \texttt{charbonneux} & \checkmark &  &  &  \\
  \texttt{charcoal} &  &  & \checkmark &  \\
  \texttt{chartreuse} & \checkmark & \checkmark &  & \checkmark \\
  \texttt{chartreuse\_\allowbreak{}fonce} &  &  &  & \checkmark \\
  \texttt{chartreux} & \checkmark &  &  &  \\
  \texttt{chataigne} & \checkmark & \checkmark &  &  \\
  \texttt{chataignier} & \checkmark &  &  &  \\
  \texttt{chatain} & \checkmark &  & \checkmark & \checkmark \\
  \texttt{chocolat} &  & \checkmark &  & \checkmark \\
  \texttt{chocolat\_\allowbreak{}clair} &  &  &  & \checkmark \\
  \bottomrule
  \end{tabular}
\end{minipage}%
\hfill
\begin{minipage}[t]{0.32\textwidth}
  \begin{tabular}{@{}>{\raggedright\arraybackslash}p{2.3cm}cccc@{}}
  \toprule
  \textbf{Colour name} & \llamaSmall & \llamaBig & \qwenSmall & \qwenBig \\
  \midrule
  \texttt{ciel} & \checkmark & \checkmark &  & \checkmark \\
  \texttt{citron} & \checkmark & \checkmark & \checkmark & \checkmark \\
  \texttt{citronne} &  &  & \checkmark &  \\
  \texttt{citrouille} &  &  &  & \checkmark \\
  \texttt{clair} &  & \checkmark &  & \checkmark \\
  \texttt{cobalt} &  & \checkmark & \checkmark & \checkmark \\
  \texttt{corail} & \checkmark & \checkmark & \checkmark & \checkmark \\
\bottomrule
  \end{tabular}
\end{minipage}%
\hfill
\begin{minipage}[t]{0.32\textwidth}
  \begin{tabular}{@{}>{\raggedright\arraybackslash}p{2.3cm}cccc@{}}
  \toprule
  \textbf{Colour name} & \llamaSmall & \llamaBig & \qwenSmall & \qwenBig \\
  \midrule
  \texttt{esmeralde} &  &  & \checkmark &  \\
  \texttt{faible} &  &  & \checkmark &  \\
  \texttt{fard} &  &  & \checkmark &  \\
  \texttt{farron} &  &  & \checkmark &  \\
  \texttt{fauve} & \checkmark & \checkmark &  & \checkmark \\
  \texttt{fauve\_\allowbreak{}clair} & \checkmark & \checkmark &  &  \\
  \texttt{fauveau} & \checkmark &  &  &  \\
  \texttt{fer\_\allowbreak{}froid} &  &  & \checkmark &  \\
  \texttt{fermeille} &  &  & \checkmark &  \\
  \texttt{fermete} &  &  & \checkmark &  \\
  \texttt{ferou} &  &  & \checkmark &  \\
  \texttt{feuillage} &  &  & \checkmark &  \\
  \texttt{feuille} &  &  & \checkmark &  \\
  \texttt{flamand} &  &  & \checkmark &  \\
  \texttt{flamant} &  &  & \checkmark &  \\
  \texttt{flamboyant} &  &  & \checkmark &  \\
  \texttt{flave} &  &  & \checkmark &  \\
  \texttt{fonce} & \checkmark & \checkmark & \checkmark &  \\
  \texttt{framboise} &  & \checkmark &  &  \\
  \texttt{framboisier} &  &  & \checkmark &  \\
  \texttt{fuchsia} & \checkmark & \checkmark &  & \checkmark \\
  \texttt{fuchsia\_\allowbreak{}pale} &  &  &  & \checkmark \\
  \texttt{glauce} &  & \checkmark &  &  \\
  \texttt{glauque} &  & \checkmark &  &  \\
  \texttt{gold} &  &  & \checkmark &  \\
  \texttt{granite} &  &  &  & \checkmark \\
  \texttt{graphite} & \checkmark &  & \checkmark & \checkmark \\
  \texttt{grenade} &  &  & \checkmark &  \\
  \texttt{grenat} & \checkmark & \checkmark & \checkmark & \checkmark \\
  \texttt{gris\_\allowbreak{}acier} & \checkmark &  &  &  \\
  \texttt{gris\_\allowbreak{}anthracien} & \checkmark &  &  &  \\
  \texttt{gris\_\allowbreak{}argente} & \checkmark & \checkmark &  &  \\
  \texttt{gris\_\allowbreak{}asperge} & \checkmark &  &  &  \\
  \bottomrule
  \end{tabular}
\end{minipage}

\caption{All unique normalised outputs extracted as candidate colour names from each model for French. A \checkmark indicates
that a model produced the name:
Llama-3.1-8B (\llamaSmall),
Llama-3.1-70B (\llamaBig),
Qwen-2.5-7B (\qwenSmall), and
Qwen-2.5-72B (\qwenBig). (Part 2/5)}
\label{tab:appendix_synonyms_fr_2}
\end{table*}

\begin{table*}[p]
\scriptsize
\setlength{\tabcolsep}{3pt}

\begin{minipage}[t]{0.32\textwidth}
  \begin{tabular}{@{}>{\raggedright\arraybackslash}p{2.3cm}cccc@{}}
  \toprule
  \textbf{Colour name} & \llamaSmall & \llamaBig & \qwenSmall & \qwenBig \\
  \midrule
  \texttt{gris\_\allowbreak{}bleu} & \checkmark & \checkmark & \checkmark &  \\
  \texttt{gris\_\allowbreak{}bleute} & \checkmark &  &  &  \\
  \texttt{gris\_\allowbreak{}cendre} & \checkmark &  &  &  \\
  \texttt{gris\_\allowbreak{}chamois} &  &  & \checkmark &  \\
  \texttt{gris\_\allowbreak{}ciel} & \checkmark &  &  &  \\
  \texttt{gris\_\allowbreak{}clair} & \checkmark & \checkmark &  &  \\
  \texttt{gris\_\allowbreak{}de\_\allowbreak{}cendre} & \checkmark &  &  &  \\
\bottomrule
  \end{tabular}
\end{minipage}%
\hfill
\begin{minipage}[t]{0.32\textwidth}
  \begin{tabular}{@{}>{\raggedright\arraybackslash}p{2.3cm}cccc@{}}
  \toprule
  \textbf{Colour name} & \llamaSmall & \llamaBig & \qwenSmall & \qwenBig \\
  \midrule
  \texttt{jaune\_\allowbreak{}flamme} &  &  & \checkmark &  \\
  \texttt{jaune\_\allowbreak{}miel} & \checkmark &  &  &  \\
  \texttt{jaune\_\allowbreak{}moutarde} & \checkmark &  &  &  \\
  \texttt{jaune\_\allowbreak{}or} &  &  & \checkmark &  \\
  \texttt{jaune\_\allowbreak{}oreille} &  &  & \checkmark &  \\
  \texttt{jaune\_\allowbreak{}pale} & \checkmark &  &  &  \\
  \texttt{jaune\_\allowbreak{}terre} & \checkmark &  &  &  \\
\bottomrule
  \end{tabular}
\end{minipage}%
\hfill
\begin{minipage}[t]{0.32\textwidth}
  \begin{tabular}{@{}>{\raggedright\arraybackslash}p{2.3cm}cccc@{}}
  \toprule
  \textbf{Colour name} & \llamaSmall & \llamaBig & \qwenSmall & \qwenBig \\
  \midrule
  \texttt{magenta} & \checkmark & \checkmark &  & \checkmark \\
  \texttt{mandarine} & \checkmark &  &  &  \\
  \texttt{marine} &  & \checkmark & \checkmark & \checkmark \\
  \texttt{maroon} &  &  & \checkmark & \checkmark \\
  \texttt{marron} & \checkmark & \checkmark &  &  \\
  \texttt{marron\_\allowbreak{}clair} & \checkmark & \checkmark & \checkmark &  \\
  \texttt{marron\_\allowbreak{}fonce} & \checkmark &  & \checkmark &  \\
  \texttt{marron\_\allowbreak{}vert} &  &  & \checkmark &  \\
  \texttt{marron\_\allowbreak{}violet} &  & \checkmark &  &  \\
  \texttt{marronclair} &  &  & \checkmark &  \\
  \texttt{matte} &  &  & \checkmark &  \\
  \texttt{mauve} & \checkmark & \checkmark & \checkmark & \checkmark \\
  \texttt{mauve\_\allowbreak{}clair} &  & \checkmark & \checkmark &  \\
  \texttt{mauve\_\allowbreak{}sombre} &  &  &  & \checkmark \\
  \texttt{melancolique} &  &  & \checkmark &  \\
  \texttt{meleze} & \checkmark &  &  &  \\
  \texttt{metalique} &  &  & \checkmark &  \\
  \texttt{miel} &  & \checkmark & \checkmark & \checkmark \\
  \texttt{moka} & \checkmark &  &  &  \\
  \texttt{mordore} & \checkmark & \checkmark &  &  \\
  \texttt{morve} & \checkmark &  &  &  \\
  \texttt{moss} &  &  & \checkmark &  \\
  \texttt{mousse} &  &  & \checkmark &  \\
  \texttt{moutarde} & \checkmark &  &  & \checkmark \\
  \texttt{mulle} & \checkmark &  &  &  \\
  \texttt{mullet} & \checkmark &  &  &  \\
  \texttt{mulsum} & \checkmark &  &  &  \\
  \texttt{mure} & \checkmark & \checkmark &  &  \\
  \texttt{nacre} &  & \checkmark &  &  \\
  \texttt{navy} &  & \checkmark & \checkmark & \checkmark \\
  \texttt{neige} &  & \checkmark & \checkmark & \checkmark \\
  \texttt{neigeux} &  &  & \checkmark &  \\
  \texttt{noir} & \checkmark &  &  &  \\
  \bottomrule
  \end{tabular}
\end{minipage}

\caption{All unique normalised outputs extracted as candidate colour names from each model for French. A \checkmark indicates
that a model produced the name:
Llama-3.1-8B (\llamaSmall),
Llama-3.1-70B (\llamaBig),
Qwen-2.5-7B (\qwenSmall), and
Qwen-2.5-72B (\qwenBig). (Part 3/5)}
\label{tab:appendix_synonyms_fr_3}
\end{table*}

\begin{table*}[p]
\scriptsize
\setlength{\tabcolsep}{3pt}

\begin{minipage}[t]{0.32\textwidth}
  \begin{tabular}{@{}>{\raggedright\arraybackslash}p{2.3cm}cccc@{}}
  \toprule
  \textbf{Colour name} & \llamaSmall & \llamaBig & \qwenSmall & \qwenBig \\
  \midrule
  \texttt{noir\_\allowbreak{}ardent} &  & \checkmark &  &  \\
  \texttt{noir\_\allowbreak{}ardoise} &  & \checkmark &  &  \\
  \texttt{noir\_\allowbreak{}bleu} & \checkmark &  &  &  \\
  \texttt{noir\_\allowbreak{}cendre} &  &  & \checkmark &  \\
  \texttt{noir\_\allowbreak{}clair} &  &  & \checkmark &  \\
  \texttt{noir\_\allowbreak{}de\_\allowbreak{}chene} & \checkmark &  &  &  \\
  \texttt{noir\_\allowbreak{}de\_\allowbreak{}chine} & \checkmark &  &  &  \\
\bottomrule
  \end{tabular}
\end{minipage}%
\hfill
\begin{minipage}[t]{0.32\textwidth}
  \begin{tabular}{@{}>{\raggedright\arraybackslash}p{2.3cm}cccc@{}}
  \toprule
  \textbf{Colour name} & \llamaSmall & \llamaBig & \qwenSmall & \qwenBig \\
  \midrule
  \texttt{olive\_\allowbreak{}drab} &  &  & \checkmark &  \\
  \texttt{olive\_\allowbreak{}fonce} &  & \checkmark &  &  \\
  \texttt{olivier} &  &  & \checkmark &  \\
  \texttt{or} & \checkmark & \checkmark & \checkmark &  \\
  \texttt{orange} & \checkmark &  &  & \checkmark \\
  \texttt{orange\_\allowbreak{}chaud} & \checkmark &  &  &  \\
  \texttt{orange\_\allowbreak{}clair} &  &  & \checkmark &  \\
  \texttt{orange\_\allowbreak{}pale} & \checkmark &  &  &  \\
  \texttt{orange\_\allowbreak{}terre} & \checkmark &  &  &  \\
  \texttt{orchidee} & \checkmark &  &  & \checkmark \\
  \texttt{outremer} &  & \checkmark &  &  \\
  \texttt{paille} &  & \checkmark &  & \checkmark \\
  \texttt{pale} &  &  & \checkmark & \checkmark \\
  \texttt{pale\_\allowbreak{}blue} &  &  & \checkmark &  \\
  \texttt{panne} &  &  & \checkmark &  \\
  \texttt{parchemin} &  &  & \checkmark &  \\
  \texttt{pardess} &  &  & \checkmark &  \\
  \texttt{pastel} & \checkmark & \checkmark & \checkmark & \checkmark \\
  \texttt{pastel\_\allowbreak{}rose} &  &  & \checkmark &  \\
  \texttt{pastel\_\allowbreak{}violet} &  & \checkmark &  &  \\
  \texttt{pastel\_\allowbreak{}yellow} &  &  & \checkmark &  \\
  \texttt{pblond} &  &  & \checkmark &  \\
  \texttt{peach} &  &  & \checkmark &  \\
  \texttt{peche} &  & \checkmark & \checkmark & \checkmark \\
  \texttt{perle} &  &  & \checkmark & \checkmark \\
  \texttt{perlee} &  &  & \checkmark &  \\
  \texttt{pervenche} &  &  & \checkmark &  \\
  \texttt{pissenlit} &  &  & \checkmark &  \\
  \texttt{pitch\_\allowbreak{}black} &  &  & \checkmark &  \\
  \texttt{pivert} &  &  & \checkmark &  \\
  \texttt{pivoine} &  &  & \checkmark &  \\
  \texttt{plomb} &  & \checkmark & \checkmark & \checkmark \\
  \texttt{plombe} &  &  & \checkmark & \checkmark \\
  \bottomrule
  \end{tabular}
\end{minipage}%
\hfill
\begin{minipage}[t]{0.32\textwidth}
  \begin{tabular}{@{}>{\raggedright\arraybackslash}p{2.3cm}cccc@{}}
  \toprule
  \textbf{Colour name} & \llamaSmall & \llamaBig & \qwenSmall & \qwenBig \\
  \midrule
  \texttt{pomme\_\allowbreak{}de\_\allowbreak{}terre} &  &  & \checkmark &  \\
  \texttt{poudre} &  &  & \checkmark & \checkmark \\
  \texttt{poupee} &  &  & \checkmark &  \\
  \texttt{poupon} &  &  & \checkmark &  \\
  \texttt{pourpre} & \checkmark & \checkmark & \checkmark & \checkmark \\
  \texttt{pourpre\_\allowbreak{}clair} & \checkmark &  & \checkmark &  \\
  \texttt{pourpre\_\allowbreak{}fonce} & \checkmark &  &  &  \\
\bottomrule
  \end{tabular}
\end{minipage}

\caption{All unique normalised outputs extracted as candidate colour names from each model for French. A \checkmark indicates
that a model produced the name:
Llama-3.1-8B (\llamaSmall),
Llama-3.1-70B (\llamaBig),
Qwen-2.5-7B (\qwenSmall), and
Qwen-2.5-72B (\qwenBig). (Part 4/5)}
\label{tab:appendix_synonyms_fr_4}
\end{table*}

\begin{table*}[p]
\scriptsize
\setlength{\tabcolsep}{3pt}

\begin{minipage}[t]{0.32\textwidth}
  \begin{tabular}{@{}>{\raggedright\arraybackslash}p{2.3cm}cccc@{}}
  \toprule
  \textbf{Colour name} & \llamaSmall & \llamaBig & \qwenSmall & \qwenBig \\
  \midrule
  \texttt{rouille} &  &  &  & \checkmark \\
  \texttt{rousseau} &  &  & \checkmark &  \\
  \texttt{roux} & \checkmark & \checkmark &  &  \\
  \texttt{rubis} & \checkmark & \checkmark & \checkmark & \checkmark \\
  \texttt{rugueux} &  &  & \checkmark &  \\
  \texttt{sable} & \checkmark & \checkmark &  & \checkmark \\
  \texttt{sable\_\allowbreak{}inverse} &  &  & \checkmark &  \\
  \texttt{sable\_\allowbreak{}olive} &  & \checkmark &  &  \\
  \texttt{sable\_\allowbreak{}verdatre} &  &  &  & \checkmark \\
  \texttt{safran} &  & \checkmark &  & \checkmark \\
  \texttt{safran\_\allowbreak{}clair} &  & \checkmark &  &  \\
  \texttt{salmon} & \checkmark &  &  &  \\
  \texttt{sang} &  &  & \checkmark &  \\
  \texttt{sanguin} &  &  & \checkmark &  \\
  \texttt{saphir} & \checkmark & \checkmark & \checkmark & \checkmark \\
  \texttt{saphir\_\allowbreak{}fonce} & \checkmark &  &  &  \\
  \texttt{sapin} &  & \checkmark &  &  \\
  \texttt{sauge} &  &  &  & \checkmark \\
  \texttt{saumon} &  & \checkmark &  & \checkmark \\
  \texttt{saumon\_\allowbreak{}clair} &  & \checkmark &  & \checkmark \\
  \texttt{scarlet} &  &  & \checkmark &  \\
  \texttt{sky} & \checkmark &  &  &  \\
  \texttt{sky\_\allowbreak{}blue} & \checkmark &  & \checkmark &  \\
  \texttt{slate} &  &  & \checkmark &  \\
  \texttt{soleil} &  &  & \checkmark & \checkmark \\
  \texttt{sombre} & \checkmark & \checkmark & \checkmark & \checkmark \\
  \texttt{sunny} &  &  & \checkmark &  \\
  \texttt{tabac} &  & \checkmark &  &  \\
  \texttt{tangerine} & \checkmark & \checkmark &  &  \\
  \texttt{taupe} & \checkmark & \checkmark & \checkmark & \checkmark \\
  \texttt{taupe\_\allowbreak{}clair} &  & \checkmark &  &  \\
  \texttt{teal} &  & \checkmark &  & \checkmark \\
  \texttt{tenebreux} &  & \checkmark &  &  \\
  \bottomrule
  \end{tabular}
\end{minipage}%
\hfill
\begin{minipage}[t]{0.32\textwidth}
  \begin{tabular}{@{}>{\raggedright\arraybackslash}p{2.3cm}cccc@{}}
  \toprule
  \textbf{Colour name} & \llamaSmall & \llamaBig & \qwenSmall & \qwenBig \\
  \midrule
  \texttt{terne} & \checkmark & \checkmark &  &  \\
  \texttt{terre} & \checkmark &  &  & \checkmark \\
  \texttt{terre\_\allowbreak{}\_\allowbreak{}trumpeter} &  &  & \checkmark &  \\
  \texttt{terre\_\allowbreak{}ailleurs} &  &  & \checkmark &  \\
  \texttt{terre\_\allowbreak{}cuite} & \checkmark &  &  &  \\
  \texttt{terre\_\allowbreak{}de\_\allowbreak{}sienne} &  & \checkmark &  &  \\
  \texttt{terre\_\allowbreak{}de\_\allowbreak{}soleil} &  &  & \checkmark &  \\
\bottomrule
  \end{tabular}
\end{minipage}%
\hfill
\begin{minipage}[t]{0.32\textwidth}
  \begin{tabular}{@{}>{\raggedright\arraybackslash}p{2.3cm}cccc@{}}
  \toprule
  \textbf{Colour name} & \llamaSmall & \llamaBig & \qwenSmall & \qwenBig \\
  \midrule
  \texttt{vert\_\allowbreak{}jauni} &  &  & \checkmark &  \\
  \texttt{vert\_\allowbreak{}marais} &  &  &  & \checkmark \\
  \texttt{vert\_\allowbreak{}marron} & \checkmark &  &  &  \\
  \texttt{vert\_\allowbreak{}menthe} &  &  &  & \checkmark \\
  \texttt{vert\_\allowbreak{}meta} & \checkmark &  &  &  \\
  \texttt{vert\_\allowbreak{}mil} & \checkmark &  &  &  \\
  \texttt{vert\_\allowbreak{}mint} & \checkmark &  &  &  \\
\bottomrule
  \end{tabular}
\end{minipage}

\caption{All unique normalised outputs extracted as candidate colour names from each model for French. A \checkmark indicates
that a model produced the name:
Llama-3.1-8B (\llamaSmall),
Llama-3.1-70B (\llamaBig),
Qwen-2.5-7B (\qwenSmall), and
Qwen-2.5-72B (\qwenBig). (Part 5/5)}
\label{tab:appendix_synonyms_fr_5}
\end{table*}